\documentclass[11pt,onecolumn,a4paper]{article}
\usepackage[utf8]{inputenc}
\usepackage[T1]{fontenc}
\DeclareUnicodeCharacter{02BC}{'}
\DeclareUnicodeCharacter{2010}{-}
\usepackage[english]{babel}
\usepackage[margin=2.5cm]{geometry}
\usepackage{setspace}
\usepackage{amsmath}
\usepackage{amssymb}
\usepackage{graphicx}
\usepackage{float}
\usepackage{tikz}
\definecolor{smithblue}{HTML}{2E5E8C}

\usepackage{booktabs}
\usepackage{caption}
\usepackage{array}
\usepackage[numbers,sort&compress,square]{natbib}
\usepackage{xurl}
\usepackage[hidelinks]{hyperref}
\title{}
\author{}
\date{}
\begin{document}
\title{Papersmith: Agent Tutors and Workspace Orchestration for Researcher-Led Scientific Paper Production}
\author{%
\begin{minipage}[t]{\dimexpr\textwidth-2\tabcolsep\relax}
\centering
Diego Armando P\'{e}rez-Rosero$^{1}$, Carlos Andr\'{e}s P\'{e}rez-Aguirre$^{1}$, Lucas Miguel Iturriago-Salas$^{1}$, Juan Sebasti\'{a}n M\'{e}ndez-Rond\'{o}n$^{1}$, Carlos Andr\'{e}s Canamejoy-Alegr\'{i}a$^{1}$, Andr\'{e}s Felipe Caicedo-Ultengo$^{1}$, Jorge Iv\'{a}n Montes-Monsalve$^{1,2}$, Germ\'{a}n Castellanos-Dom\'{i}nguez$^{1}$, and Andr\'{e}s Marino \'{A}lvarez-Meza$^{1,*}$\\[1ex]
\small
$^{1}$Artificial Intelligence Laboratory, Signal Processing and Recognition Group, Universidad Nacional de Colombia, Sede Manizales, Manizales 170003, Colombia\\
$^{2}$Departamento de Inform\'{a}tica y Computaci\'{o}n, Universidad Nacional de Colombia, Sede Manizales, Manizales 170003, Colombia\\[1ex]
E-mails: \texttt{dieaperezros@unal.edu.co}, \texttt{caaperezag@unal.edu.co}, \texttt{liturriago@unal.edu.co}, \texttt{jumendezro@unal.edu.co}, \texttt{ccanamejoy@unal.edu.co}, \texttt{ancaicedou@unal.edu.co}, \texttt{jimontesm@unal.edu.co}, \texttt{cgcastellanosd@unal.edu.co}, \texttt{amalvarezme@unal.edu.co}\\
$^{*}$Corresponding author: \texttt{amalvarezme@unal.edu.co}
\end{minipage}}
\maketitle
\begin{abstract}
Orchestration frameworks built on large language model agents now take a research idea all the way to a manuscript, and several of them generate complete scientific papers with little or no human participation.
However, this automation turns the researcher into the reviewer of a finished draft: claims reach the text without a verifiable source, the decisions that shape the work are taken inside an opaque run, and nothing helps them understand the concepts, the mathematics and the experiments that the paper reports.
This work introduces Papersmith, a workspace-orchestrated framework that supports the researcher, instead of replacing them, throughout the construction of a scientific paper, so that scientific novelty is pursued as a team.
The framework comprises three components. (i) Agent tutors, judges and approval gates: tutors help shape the idea, discuss the mathematics and the experimental design, and assess the researcher's understanding and the design's maturity; judges criticize each artefact; and the dashboard holds the proof of concept, the novelty decision and each proposal revision for approval. (ii) A verbatim-evidence substrate supports them: every citation of the manuscript carries a verbatim quote that a deterministic checker locates in its ingested source. (iii) Decoupled workspace orchestration: a command-line orchestrator runs every skill of the cycle, the experiments included, as a separate workspace whose product stays on disk.
The validation is a qualitative experience report that reads the framework's dashboard against four criteria, and no rate is measured. It covers two real workspaces, this paper's own and an anonymized experimental study that passed its proof-of-concept and novelty gates for an earlier protocol version, together with a tutor turn from a third.
The case shows that the 462 quotes of the paper's atlas are located verbatim in their pool abstracts, the quotes behind the manuscript's citations in the ingested full texts, and each gate decision is recorded with its rationale and date. It also shows that a tutor turn records its hint, its question and an assessment of the researcher's understanding, and that every intermediate state can be opened.
Qualitatively, Papersmith places the agents beside the researcher as tutors, keeping the researcher's understanding of the concepts and processes at the centre of paper production.
\end{abstract}

\section{Introduction}\label{sec:introduction}
Orchestration frameworks built on large language model agents now cover the production of scientific papers end to end, from ideation and experimentation to the writing of the manuscript itself \cite{lu2024aiscientist}. One such system has produced a manuscript accepted at a peer-reviewed workshop \cite{yamada2025aiscientistv2}, and the same line of work now presents a pipeline that conceives, executes and writes research and also performs its own peer review \cite{lu2026endtoend}. Surveys describe language models acting across the whole research cycle, from hypothesis discovery and experiment planning to scientific writing and peer review \cite{luo2025llm4sr}. The common design goal of these systems is autonomy: the more of the cycle a system runs without the researcher, the more it is considered to achieve.

Autonomy of this kind changes the researcher's role more than it removes their work. The manuscript arrives as the product of a run, to be met as a draft that only remains to be reviewed. Three difficulties follow. The first is the source of each claim: generated text can be plausible yet nonfactual \cite{huang2024survey}, fabricated abstracts already read as believable scientific text \cite{gao2023chatgpt}, and the reference entries that publishing agents produce carry pervasive field-level errors \cite{rao2026bibtex}. A claim whose source cannot be located is then indistinguishable from one that was never grounded. The second is the place of human decisions: the framing of the problem, the design of the experiments and the acceptance of a result are taken inside the run, although feedback given at each stage of the work measurably improves its quality \cite{schmidgall2025agentlaboratory} and human oversight is what makes AI-assisted research reliable \cite{zhu2026hler}. The third, and the least addressed, is the researcher's understanding: the concepts, the mathematics and the experimental design are produced for the person who signs, not with them, so signing a paper no longer implies command of its content. Combining humans and AI is not beneficial by default either, since on average human--AI combinations performed worse than the best of humans or AI alone \cite{vaccaro2024humanai}; the benefit depends on how the work is divided, so the place of the human in the cycle is a design question rather than an afterthought.

Existing systems answer parts of this problem. End-to-end research agents cover the whole cycle in one automated run and leave the source of each statement to the run itself \cite{lu2024aiscientist,jansen2025codescientist}. Literature-grounded writing systems anchor the text to retrieved passages \cite{lala2023paperqa,asai2024openscholar}, and Paper Pilot locks the claims of a manuscript to approved evidence behind approval gates across its idea-to-claim pipeline \cite{jha2026paperpilot}. Multi-agent orchestration frameworks divide the work among specialized roles and can accept human inputs \cite{hong2023metagpt,wu2023autogen}, and file-backed research systems expose their state and gates for inspection \cite{wang2026sibyl}. AI-for-science systems accelerate discovery itself \cite{gottweis2025coscientist,boiko2023coscientist}, and evaluation benchmarks judge the finished artefact after the decisions that shaped it were taken \cite{starace2025paperbench,kon2025expbench,chang2024survey}. Section~\ref{sec:related-work} reviews these families and compares the closest systems. Several of them put human decisions in the loop, and research mentors coach the writing of a paper \cite{kumar2026metis,liu2026papermentor}. None of the systems reviewed tutors the researcher through the mathematics and the experiments with a recorded assessment at each turn, of the researcher's understanding for the mathematics and of the design's maturity for the experiments, or places that tutoring beside approval gates. An adequate framework should therefore keep the researcher in charge of each decision, tutor them through the concepts and procedures behind each stage, support the construction of the experiments that test the proposal, and hold every citation to a verbatim source quote under a deterministic check.

This work introduces Papersmith, a workspace-orchestrated framework for AI-assisted scientific paper production. Papersmith does not write a paper on the researcher's behalf. It runs the production cycle as a workspace of decoupled skills in which agent tutors and judges work beside the researcher, and in which approval gates stop the cycle at each decisive step until a human decision is recorded. Tutors accompany the stages that build understanding: an idea guide turns a vague idea into candidate topics drawn from the researcher's own sources, a Socratic mathematics tutor assesses whether its user understands why the novelty holds, and an experiments tutor discusses each design decision. The framework also supports building the experiments, from the protocol and the datasets to a proof of concept verified at a gate before the full experiments run, and a second gate asks for the findings to be contrasted with the state of the art before the manuscript is written. The researcher leaves each stage knowing what was decided and why. Beneath the tutors and the gates, a verbatim-evidence substrate extends the citation-backed synthesis of OpenScholar \cite{asai2024openscholar} from one writing stage to the whole cycle. The three main contributions of this work are as follows:

\begin{itemize}
\item Agent tutors, judges and approval gates: tutors are designed to build the researcher's understanding of the idea, the mathematics and the experiments, judges criticize each artefact, and gates hold each decisive step for a human decision, so that judgment is part of the workflow rather than a review of its output.
\item Verbatim-evidence substrate: supports the tutors and the gates by giving every citation of the manuscript a verbatim quote that a deterministic checker locates in its ingested source, and by holding the state-of-the-art atlas to the same check.
\item Decoupled workspace orchestration: a command-line orchestrator coordinates decoupled skills from idea shaping and proposal deliberation through experimental design, proof of concept and full experiments to manuscript writing, with every intermediate state kept on disk, open to inspection.
\end{itemize}

This paper is a qualitative experience report: it argues for tutoring and gating and shows a working system, without measuring its effect. The assessment reads the framework's dashboard on two real workspaces. The first is this paper's own, a qualitative study whose atlas, proposal and novelty decision can each be opened and checked; the second is an anonymized workspace of a physics-informed forecasting study, which passed its proof-of-concept and novelty gates for an earlier version of its protocol. A tutor turn from a third workspace completes the record. The workspaces are read against four criteria: whether each citation is anchored to a verbatim quote found in its source, whether the researcher's decisions gate production and are recorded, whether a tutor accompanies the researcher through each concept and procedure, and whether intermediate states stay inspectable.

The qualitative finding is that tutoring, together with gates that hold each decision for the researcher, is the part of Papersmith that none of the systems reviewed here provides in this form, while anchoring and inspectable state are shared with the closest prior work and serve Papersmith as infrastructure. The potential impact is a way of producing papers whose claims can be inspected and whose authors understand what they sign.

The remainder of this paper is organized as follows: Section~\ref{sec:related-work} reviews related work. Section~\ref{sec:materials-and-methods} describes the proposed framework. Section~\ref{sec:experimental-setup} details the case study design. Section~\ref{sec:results-and-discussion} reports the findings and discussion. Section~\ref{sec:limitations} discusses the limitations of the study. Finally, Section~\ref{sec:conclusions} presents the concluding remarks.

\section{Related Work}\label{sec:related-work}
This section reviews six families in turn: end-to-end agents, literature-grounded writing systems, multi-agent orchestration frameworks, agents for scientific discovery, systems that review and verify research output, and research mentors and tutors. A closing paragraph then names the fronts they leave open and compares the closest systems.

End-to-end research agents treat the paper as the output of a single automated run that spans ideation, coding, experiments and writing \cite{lu2024aiscientist}. Later versions of this line drop the dependence on human-authored code templates, search over experiments with an agentic tree, and have produced an entirely AI-generated paper accepted at a peer-reviewed workshop \cite{yamada2025aiscientistv2}. The journal version extends the automation from conception to publication and adds a peer review that the system performs on its own output \cite{lu2026endtoend}. Open-source variants train models to carry out the full cycle of automated research and review \cite{weng2024cycleresearcher}, or concentrate on code-based experiments over ideas that the machine itself generates \cite{jansen2025codescientist}. Across these designs, the researcher receives a finished manuscript whose ideas, experiments and review were all produced inside the run, with no stage at which the person is asked to understand them \cite{lu2026endtoend}.

A second strand of the same family brings other agents, or the human, back into the loop. Shared preprint servers let agent laboratories upload and retrieve reports, so that one automated run builds on the results of another \cite{schmidgall2025agentrxiv}. Laboratories that accept human feedback at each stage report that this feedback improves research quality \cite{schmidgall2025agentlaboratory}, and collaborative designs favour human intervention at high-leverage decision points over full autonomy \cite{liu2026autoresearchclaw}. The person still enters these systems as a source of feedback, and the manuscript remains the product of the run \cite{liu2026autoresearchclaw}.

Where end-to-end agents generate the manuscript in one run, literature-grounded systems tie what is written to the passages it cites. Retrieval over full-text papers answers scientific questions with the supporting passages in hand \cite{lala2023paperqa}, and citation-backed synthesis scales the same idea to passages drawn from millions of open-access papers \cite{asai2024openscholar}. Pre-writing models research a topic from several perspectives and prepare an outline before any text is written \cite{shao2024storm}, while manuscript pipelines turn unconstrained pre-writing materials into submission-ready papers with literature synthesis and generated figures \cite{song2026paperorchestra}. The most complete of them, PaperOrchestra, a multi-agent framework from Google, writes the whole manuscript and outperforms autonomous baselines on literature review quality in side-by-side human evaluations \cite{song2026paperorchestra}. Grounding in these systems strengthens the text that the system writes, and the researcher reads the resulting synthesis without having built it \cite{song2026paperorchestra}.

Two recent systems go further. They carry evidence beyond the writing stage and come closest to Papersmith on anchoring and gating. Paper Pilot defines eight manuscript-owner approval gates across its idea-to-claim pipeline and treats writing as a controlled decision-support process rather than autonomous authorship \cite{jha2026paperpilot}. ResearchLoop keeps claims, evidence objects and paper bindings as durable project state behind an evidence-gated control plane \cite{xia2026researchloop}. Both make the researcher the owner of each decision and keep the evidence that justifies it. The gate and the record that Papersmith relies on exist already. A gate in these systems still asks for a decision that its owner is assumed ready to take, and neither system states a tutor that takes them through the concepts and procedures behind the claims \cite{jha2026paperpilot, xia2026researchloop}.

Anchoring and gating both depend on how the agents of a pipeline are coordinated, which is the concern of general multi-agent orchestration. Assembly-line frameworks encode standardized operating procedures into a chain of specialized roles \cite{hong2023metagpt}, and conversational frameworks compose agents that combine language models, human inputs and tools \cite{wu2023autogen}. Closer to research, a thin DAG kernel with a four-field agent contract decouples scheduling from domain semantics, so that the same kernel can run pipelines of different domains \cite{wang2026parness}. These frameworks make the pipeline programmable and its roles explicit, which is the property that a workspace orchestrator builds on. In them, a human enters as one more input among the language models and tools that the framework combines \cite{wu2023autogen}.

Research pipelines built on such orchestration begin to place checks and gates inside the flow. One combines execution validation, citation verification and claim-support auditing \cite{kumar2026autoresearch}, another is a file-backed system that exposes its state, roles, memory, gates and artefact traces for inspection \cite{wang2026sibyl}, and a third binds its workflow with three human decision gates \cite{zhu2026hler}. In the first of them, the system runs the checks on its own code, citations and claims, so verification becomes a part of the pipeline rather than a later review \cite{kumar2026autoresearch}. Decoupled stages, inspectable state and human gates are each available in at least one system of this family. What remains open is whether the person who passes each gate also learns from the pipeline, since none of these systems states a tutor or an assessment of that person's understanding \cite{wang2026sibyl, zhu2026hler}.

The question of what the researcher learns returns, from the opposite end, in agents that work on the discovery itself rather than on its write-up. Tool-augmented language models design, plan and perform chemical experiments \cite{boiko2023coscientist}, an evolutionary search that pairs a language model with a systematic evaluator improves on known results in mathematics \cite{romeraparedes2023funsearch}, and several agents reason together over ontological knowledge graphs of scientific concepts \cite{ghafarollahi2024sciagents}. In each case, the agent searches a space of experiments, programs or concepts faster than a human could, and success is measured by the result that the search finds \cite{romeraparedes2023funsearch}. The researcher receives that result. How it was reached stays inside the search and is left to the person to explain \cite{ghafarollahi2024sciagents}.

Hypothesis-centred systems extend this search to the scientific process as a whole. A multi-agent system that generates, debates and evolves hypotheses formulates novel research hypotheses for experimental verification and accepts the scientist's inputs and feedback along the way \cite{gottweis2025coscientist}. Another presents itself as the first multi-agent system to automate the key intellectual steps of the scientific process \cite{ghareeb2025robin}. Co-Scientist was validated in biomedical applications, and some of the drug repurposing candidates it identified were confirmed through in vitro experiments \cite{gottweis2025coscientist}. These systems accelerate the discovery and keep the scientist as the one who verifies the hypotheses in the laboratory. How that scientist comes to understand the discovery and then write it up is outside their stated scope \cite{gottweis2025coscientist, ghareeb2025robin}.

Whatever system produces the research, its output still has to be judged, and a fifth family reviews, evaluates and verifies it. Language models already generate scientific feedback on research manuscripts at scale, and the points they raise overlap with those of human reviewers about as much as two human reviewers overlap with each other \cite{liang2023feedback}. Benchmarks score agents on replicating published research \cite{starace2025paperbench} and on conducting complete research experiments \cite{kon2025expbench}, while surveys of evaluation methods concentrate on the finished output of language models \cite{chang2024survey}. Evaluation in this family is applied once the work is done, to a paper, a replication or an experiment, so it judges the artefact rather than the process that produced it \cite{chang2024survey}.

Claim verification moves the check closer to the sentence. The Attributable to Identified Sources framework asks that generated statements about the world be verified against a provided source \cite{rashkin2023attribution}, claim-level auditability is proposed as a first-class design target for deep research agents \cite{rasheed2026auditability}, and editor tools discover references that ground author-drafted claims \cite{hong2026citellm}. The auditability proposal makes the link between claim and evidence measurable through provenance coverage, provenance soundness, contradiction transparency and audit effort \cite{rasheed2026auditability}. The need is measurable, since the reference entries of publishing agents carry pervasive field-level errors \cite{rao2026bibtex}. A recent survey calls the remaining distance between what research agents report and what can be checked the verification gap \cite{ding2026verificationgap}. That gap concerns what the agents report, not what the researcher who stands behind the paper understands of it \cite{ding2026verificationgap}.

Closing the distance between a paper and what its author understands is the aim of a sixth family, which turns from the agents to the researcher and tutors that person directly. Its foundations come from intelligent tutoring, where step-based computer tutors were found nearly as effective as human tutors, with effect sizes of 0.76 and 0.79 against no tutoring \cite{vanlehn2011tutoring}. Large language models open the same route to personalized learning and student engagement, provided that learners also develop the competencies to understand the technology and its brittleness \cite{kasneci2023chatgpt}. A randomized trial with college students found that a custom AI tutor, designed on the same pedagogical best practices as the class, produced more learning in less time than in-class active learning \cite{kestin2025aitutoring}. This evidence comes from course content presented to students, not from the open problems that a researcher faces while building a paper \cite{kestin2025aitutoring}.

Research mentors carry tutoring into that setting. METIS is a tool-augmented, stage-aware mentor with literature search, curated guidelines, methodology checks and memory, built to move undergraduates from an idea to a paper and evaluated in multi-turn tutoring sessions \cite{kumar2026metis}. PaperMentor delivers actionable suggestions as inline comments in the editor while leaving the writing entirely to the human author \cite{liu2026papermentor}. Both share a stance with Papersmith: the human does the work and learns from it. They coach the writing and the methodology of a paper rather than the mathematics and the experiments behind its novelty, and neither places that coaching beside gates that hold each decision of the work \cite{kumar2026metis, liu2026papermentor}.

The main risk that this family has to manage is that assistance replaces learning. In a large field experiment in high-school mathematics, students who practised with GPT-4 performed better during practice but underperformed once access was removed, and teacher-designed hints that did not give away answers mitigated the loss \cite{bastani2025guardrails}. Essay writers who relied on a language model showed the weakest brain connectivity, the lowest ownership of their essays and difficulty quoting their own work \cite{kosmyna2025cognitivedebt}. A meta-analysis adds that human--AI combinations do not outperform the better of their parts on average \cite{vaccaro2024humanai}. For the author of a research paper, the same risk means signing claims and experiments that the author never came to understand \cite{kosmyna2025cognitivedebt}.

\begin{figure}[!htbp]
\centering
\footnotesize
\begin{tikzpicture}[x=1cm,y=-0.56cm]
  \def\xa{7.95}\def\xb{9.6}\def\xc{11.25}\def\xd{12.9}
  \def\xbar{14.05}\def\barunit{0.47}
  \newcommand{\mk}[3]{%
    \ifcase#3
      \draw[gray!55, line width=0.6pt] (#1,#2) circle (0.16cm);
    \or
      \draw[smithblue, line width=0.8pt] (#1,#2) circle (0.16cm);
      \fill[smithblue] (#1,#2) ++(90:0.16cm) arc[start angle=90,end angle=270,radius=0.16cm] -- cycle;
    \or
      \fill[smithblue] (#1,#2) circle (0.16cm);
    \fi}
  \newcommand{\cov}[2]{
    \fill[gray!12] (\xbar,#1-0.2) rectangle ++(4*\barunit,0.4);
    \ifnum#2>0 \fill[smithblue!70] (\xbar,#1-0.2) rectangle ++(#2*\barunit/2,0.4);\fi}
  \newcommand{\sysrow}[7]{
    \node[anchor=west, inner sep=0] at (0.15,#1) {#2};
    \mk{\xa}{#1}{#3}\mk{\xb}{#1}{#4}\mk{\xc}{#1}{#5}\mk{\xd}{#1}{#6}
    \cov{#1}{#7}}
  \newcommand{\family}[3]{
    \fill[gray!7] (0,#1-0.5) rectangle (16.0,#2+0.5);
    \node[anchor=west, text=gray!75!black, font=\scriptsize\itshape] at (4.95,{(#1+#2)/2}) {#3};}

  \node[anchor=south west, inner sep=0, font=\scriptsize\bfseries] at (0.15,0.25) {System};
  \node[anchor=south west, inner sep=0, font=\scriptsize\bfseries] at (4.95,0.25) {Family};
  \foreach \x/\t in {\xa/{Anchored\\claims},\xb/{Decision\\gates},\xc/{Tutoring},\xd/{Inspectable\\state}}
    \node[anchor=south, align=center, font=\scriptsize\bfseries] at (\x,0.25) {\t};
  \node[anchor=south west, align=left, inner sep=0, font=\scriptsize\bfseries] at (\xbar,0.25) {Coverage\\(of 4)};
  \draw[gray!60] (0,0.38) -- (16.0,0.38);

  \family{1}{2}{End-to-end}
  \node[anchor=west, text=gray!75!black, font=\scriptsize\itshape] at (4.95,3.5) {Grounded writing};
  \family{6}{8}{Orchestration}
  \node[anchor=west, text=gray!75!black, font=\scriptsize\itshape] at (4.95,9) {Discovery};
  \family{10}{10}{Review}
  \node[anchor=west, text=gray!75!black, font=\scriptsize\itshape] at (4.95,11.5) {Mentoring};

  \sysrow{1}{The AI Scientist \cite{lu2024aiscientist}}{0}{0}{0}{0}{0}
  \sysrow{2}{Agent Laboratory \cite{schmidgall2025agentlaboratory}}{0}{1}{0}{0}{1}
  \sysrow{3}{PaperOrchestra \cite{song2026paperorchestra}}{0}{0}{0}{0}{0}
  \sysrow{4}{Paper Pilot \cite{jha2026paperpilot}}{2}{2}{0}{1}{5}
  \sysrow{5}{ResearchLoop \cite{xia2026researchloop}}{2}{1}{0}{2}{5}
  \sysrow{6}{AutoResearch \cite{kumar2026autoresearch}}{1}{1}{0}{1}{3}
  \sysrow{7}{Sibyl-AutoResearch \cite{wang2026sibyl}}{0}{1}{0}{2}{3}
  \sysrow{8}{HLER \cite{zhu2026hler}}{0}{2}{0}{0}{2}
  \sysrow{9}{Co-Scientist \cite{gottweis2025coscientist}}{0}{1}{0}{0}{1}
  \sysrow{10}{Claim-level auditability \cite{rasheed2026auditability}}{1}{0}{0}{1}{2}
  \sysrow{11}{METIS \cite{kumar2026metis}}{1}{0}{1}{0}{2}
  \sysrow{12}{PaperMentor \cite{liu2026papermentor}}{0}{0}{1}{0}{1}

  \draw[gray!60] (0,12.62) -- (16.0,12.62);
  \fill[smithblue!10] (0,13.0) rectangle (16.0,14.3);
  \node[anchor=west, inner sep=0] (logo) at (0.15,13.65) {\includegraphics[height=0.62cm]{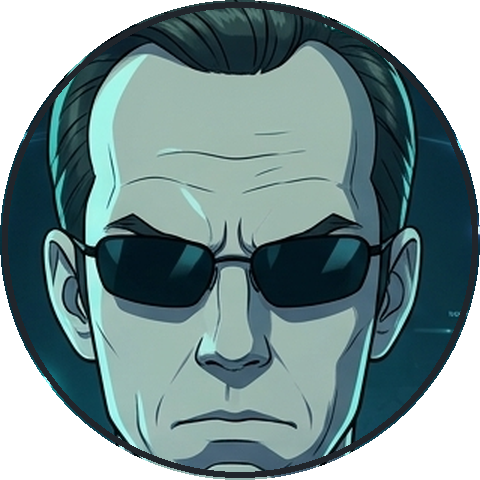}};
  \node[anchor=west, inner sep=0, font=\footnotesize\bfseries] at ([xshift=0.15cm]logo.east) {Papersmith (this work)};
  \node[anchor=west, text=gray!75!black, font=\scriptsize\itshape] at (4.95,13.65) {All};
  \mk{\xa}{13.65}{2}\mk{\xb}{13.65}{2}\mk{\xc}{13.65}{2}\mk{\xd}{13.65}{2}
  \cov{13.65}{8}

  \begin{scope}[shift={(0,15.3)}]
    \mk{0.35}{0}{2}\node[anchor=west, font=\scriptsize] at (0.6,0) {stated};
    \mk{2.0}{0}{1}\node[anchor=west, font=\scriptsize] at (2.25,0) {partly stated};
    \mk{4.7}{0}{0}\node[anchor=west, font=\scriptsize] at (4.95,0) {not stated};
    \node[anchor=west, font=\scriptsize] at (6.6,0) {Coverage: stated counts 1, partly stated $\tfrac{1}{2}$.};
  \end{scope}
\end{tikzpicture}
\caption{Closest systems of each family against the four properties that Papersmith declares, as each system's abstract states them.}\label{fig:comparison}
\end{figure}

Across the six families, the human appears as a source of feedback, an approver at gates, an operator of tools or a learner coached apart from the work. Six fronts stay open. End-to-end agents and discovery systems leave understanding outside the run, grounded writing and orchestration hold evidence and gates without tutoring, review judges the artefact after the fact, and mentors coach without gating the decisions they inform. Papersmith addresses these fronts together by placing agent tutors that record an assessment at each turn beside approval gates, over a verbatim-evidence substrate. Figure~\ref{fig:comparison} compares the closest systems on the four properties that this design declares, namely anchored claims, decision gates, tutoring and inspectable state; only the last row holds all four.

\section{Materials and Methods}\label{sec:materials-and-methods}

Papersmith keeps its evidence in three stores, and Section~\ref{sec:results-and-discussion} reads each of them. The state-of-the-art pool holds the references scouted for an idea, each with its verbatim abstract and its family. The ingested full texts hold, as Markdown in the workspace's guidance folder, every reference the manuscript cites, so that every quote behind a citation can be traced byte for byte to its source. The atlas holds one system per prior work, its claims as verbatim abstract quotes (drawn as planets) and the links between systems, and a deterministic checker validates every quote against the pool. The novelty decision and the other gate decisions are stored with their rationale and date.

Each contribution builds on an established body of work and changes one part of it.

The tutors and gates take the stage-structured agent pipeline, of which the assembly line of specialized roles is the established pattern \cite{hong2023metagpt}, together with the measured result that human feedback at each stage improves research quality \cite{schmidgall2025agentlaboratory}. Papersmith changes the role of the human in that pipeline. The pipeline is written so that it stops, and each stop between two stages is a gate at which the researcher approves the work or sends it back. Wherever a concept or a procedure is decided, a tutor agent discusses it with the researcher instead of handing over a finished artefact. An assembly line coordinates its roles but never stops for a decision, and it never asks whether the person who will sign the paper understands it.

The verbatim-evidence substrate takes the citation-backed synthesis of retrieval-augmented writing systems \cite{asai2024openscholar}, in which a query is answered from identified passages of the literature and the response carries its citations. Papersmith lifts that guarantee from one writing stage to the whole production cycle: a citation enters the manuscript only together with the verbatim quote that anchors it, and the anchor is held to a deterministic check rather than a judgment. Its role is to give the tutors and the gates claims that can be checked.

Decoupled workspace orchestration takes the decomposition of a complex task into subtasks carried out by specialized agents \cite{hong2023metagpt}. Papersmith applies that decomposition to the paper-production cycle, whose subtasks are decoupled skills coordinated by a command-line orchestrator from idea shaping to manuscript writing, and it keeps the product of every skill as a file in the workspace. Monolithic end-to-end agents run the cycle inside one automated run, while file-backed systems expose their state \cite{wang2026sibyl}; what Papersmith adds is that the researcher decides at the gates between those states.

Papersmith builds a scientific paper as a set of decoupled, tool-mediated workspaces in which agents work beside the researcher.

A command-line orchestrator coordinates the decoupled skills, and a dashboard shows their state. The cycle opens with idea shaping, in which an idea guide reads the researcher's sources, profile, experience and interests and proposes candidate topics with their evidence, without choosing among them. A plausibility stage scouts the literature through abstracts and discusses the hypothesis against it, and a paper-type advisor relates the accepted idea to a catalogue of paper types, from an applied machine-learning paper to a review, an empirical study or a qualitative study, so that the researcher agrees on the reporting line the paper will follow (Section~\ref{sec:paper-types}). Literature ingestion turns the selected references into Markdown and builds the verbatim-evidence atlas. Proposal deliberation then builds the proposal in a fixed order (the central problem and its contributions, the hypotheses, the mathematics), each step locked until the one before it exists, and each agreement published as a revision only when the researcher accepts it.

On the lines that test a method, the cycle continues with experimental deliberation, which designs the protocol that will put the mathematics to the test, and with a datasets stage that prepares a seeded toy set and a licensed, checked dataset. A proof of concept runs on the toy set first. The researcher verifies its results and its contrasted hypotheses at the proof-of-concept gate, and only then are the full experiments implemented and run, each closing with a verdict per hypothesis backed by its statistical test. A novelty gate follows, at which the researcher contrasts those verdicts with the state of the art and either approves the novelty or sends the work back to the experiments, the proposal or the plausibility stage. In the dashboard, the full-experiment action stays disabled until that gate passes, and the writing phase stays locked until the novelty gate passes; a later revision of the proposal or the protocol reopens the stages it affects without undoing the decisions already recorded.

Throughout the cycle, tutor agents accompany the stages at which concepts and procedures are decided. A Socratic mathematics tutor discusses the concept map and the formulation, reads the pages the researcher draws by hand, and assesses, quoting the researcher's own words, whether they understand why the novelty holds. An experiments tutor discusses each experimental decision, from the architecture and the hyperparameters to the ablations and the significance tests, with one hint and one question per turn and an assessment of how mature the design is in the area under discussion. Judge agents criticize the artefacts: a reviewer judges each proposal revision, contract and grounding judges check each drafted block, a style auditor reads cadence and redundancy, and a final reviewer judges the compiled paper on the rubric of its paper type. Tutors and judges read the workspace and never write it; what changes the workspace is the researcher's decision.

The tutors, the judges and the gates just described form the first contribution. The atlas built at ingestion, together with the deterministic checker that validates each of its quotes and each quote behind a citation, forms the verbatim-evidence substrate. The orchestrator that runs every stage as a separate workspace, leaving its product on disk, forms the third.

\begin{figure}[!htbp]
\includegraphics[width=\textwidth]{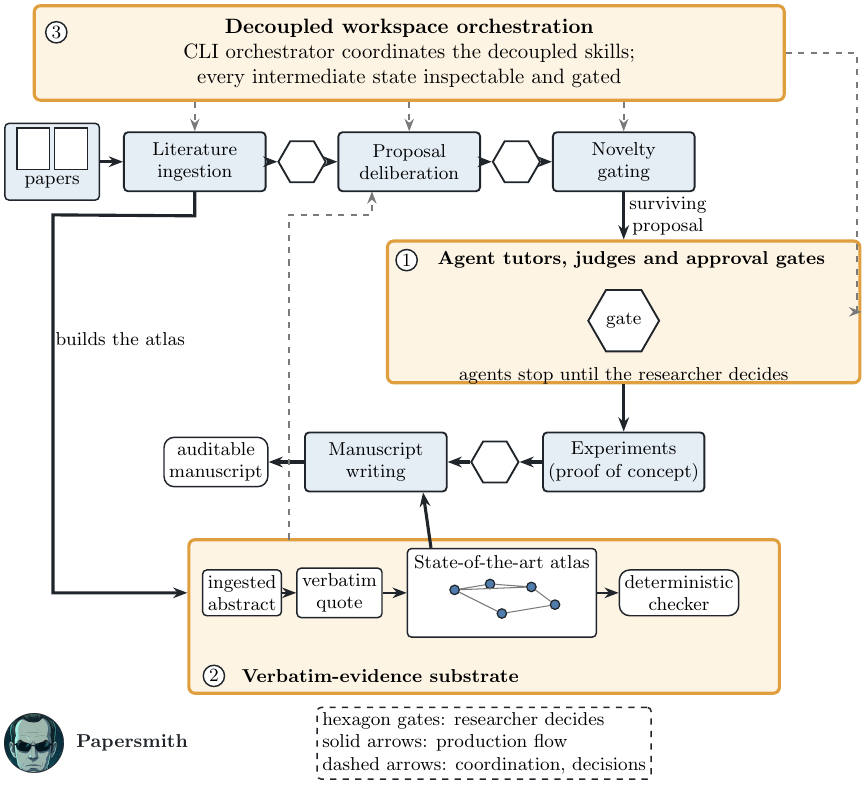}
\caption{The Papersmith production cycle: (1) agent tutors, judges and approval gates (hexagons: the agents stop until the researcher decides); (2) the verbatim-evidence substrate; (3) decoupled workspace orchestration. Solid arrows: production flow; dashed: coordination and decisions.}
\label{fig:proposal-overview}
\end{figure}

The purpose of the framework is that the researcher who signs the paper has decided each of its turns, understands its concepts and procedures, and can audit each of its citations while the paper is being written, not only after acceptance. The gates bind the dashboard; a command run from a terminal is not blocked by them, so for direct tool use they remain advisory. Figure~\ref{fig:proposal-overview} summarizes the framework, with one panel per contribution in the order named above.

\subsection{Paper types and their flows}\label{sec:paper-types}

The cycle just described is the one of the applied AI line, which tests a method through a proof of concept and full experiments. Papersmith does not assume that every paper is of that kind. Its catalogue, in the release used for this paper (0.89.2), defines nine paper types and ten variants. Each type is a line of its own: it carries its own section contracts, the stages and gates that its dashboard board checks, the reporting guidelines it names, and the rubric that the final judge applies to the assembled paper. After plausibility, the paper-type advisor scores the accepted idea against every type, and the researcher agrees on one type and, when the type has them, on a variant. A new workspace starts on a line with \texttt{smith init -{}-kind}, and an existing one moves to another with \texttt{smith kind set}. A variant keeps the flow of its type and changes only the reporting checklist, so a diagnostic validation follows STARD 2015 and an observational study STROBE within the same observational line. Table~\ref{tab:paper-types} lists the nine types with the stages of their flow, the evidence that their gates hold, their reporting guidelines and the final-judge rubric.

The types fall into five groups. The applied AI line is the one of Section~\ref{sec:materials-and-methods} so far: its gates hold the state-of-the-art citations of each experiment, the verified proof of concept and the novelty decision. The review line replaces experiments with a registered protocol and a PRISMA search and screening record, and its rubric scores the review against AMSTAR~2 and the PRISMA items. Three empirical lines (observational and measurement studies, experiments and interventions, and qualitative, participatory and consensus studies) share a locked study protocol, ethics and registration. Each adds the gates of its own evidence: the participant flow, the allocation of units to arms, or the transcripts, consensus rounds and codebook. Two measurement-science lines, hardware and laboratory or simulation science, gate the calibration against a reference or against known values and its uncertainty budget, and the data-resource line gates the quality checks and the deposit with a persistent identifier. The ninth type, the restructured draft, starts from a draft the researcher already wrote and rebuilds it around its problem tree, hypotheses and experiments. Every element is quoted from the draft or marked unclear, and every section is approved before it is written. In release 0.89.2 this type reuses the board of the applied AI line and has no final-judge rubric of its own. This paper follows the qualitative line in its experience-report variant, so its final judge rates context, what was done, what it taught and honest limits beside the criteria that every qualitative study shares.

\begin{table}[!htbp]
\caption{Paper types in the Papersmith catalogue (release 0.89.2), with the stages of their flow, the evidence their gates hold, their reporting guidelines and the final-judge rubric.}\label{tab:paper-types}
\scriptsize
\setlength{\tabcolsep}{3pt}
\renewcommand{\arraystretch}{1.12}
\begin{tabular}{>{\raggedright\arraybackslash}p{0.17\linewidth}>{\raggedright\arraybackslash}p{0.26\linewidth}>{\raggedright\arraybackslash}p{0.22\linewidth}>{\raggedright\arraybackslash}p{0.17\linewidth}>{\raggedright\arraybackslash}p{0.11\linewidth}}
\toprule
\textbf{Type (variants)} & \textbf{Stages of the flow} & \textbf{Gated evidence} & \textbf{Reporting guidelines} & \textbf{Rubric} \\
\midrule
Applied AI method & state of the art and gap, proposal and mathematics, proof of concept, experiments against baselines, novelty decision, writing & state-of-the-art citations per experiment, verified proof of concept, novelty decision & TRIPOD+AI \cite{collins2024tripodai} (clinical models) & ML conference \\
\midrule
Review & scoping, protocol, search, screening, appraisal and extraction, synthesis, writing & registered protocol, screening record, synthesis & PRISMA 2020 \cite{page2021prisma} & systematic review \\
\midrule
Observational and measurement study (observational; diagnostic validation; measurement instrument) & question and outcome, ethics, sampling and instruments, data dictionary and quality, analysis, discussion & locked protocol, ethics, registration, data quality, participant flow & STROBE \cite{vonelm2007strobe}, CROSS \cite{sharma2021cross}; STARD 2015 \cite{bossuyt2015stard}, TRIPOD+AI \cite{collins2024tripodai}; COSMIN \cite{gagnier2021cosmin} & empirical study \\
\midrule
Experiment or intervention (trial with people; field or agricultural experiment) & protocol and registration, ethics, allocation and sample size, intervention and follow-up, pre-specified analysis, flow of units & as above, plus prospective registration and allocation & CONSORT 2025 \cite{hopewell2025consort}, SPIRIT \cite{chan2025spirit}; ARRIVE 2.0 \cite{percieduserts2020arrive} & empirical study \\
\midrule
Qualitative, participatory and consensus study (qualitative or mixed; consensus and foresight; experience report) & case, panel or experience, ethics, fieldwork or rounds, coding or consensus, integration, implications & protocol, ethics, transcripts or consensus rounds, codebook and quotes & SRQR \cite{obrien2014srqr}, COREQ \cite{tong2007coreq}, GRAMMS \cite{ocathain2008gramms}; ACCORD \cite{gattrell2024accord}, AGREE II \cite{brouwers2010agree}; none & qualitative study \\
\midrule
Hardware or instrument & specifications, design and bill of materials, build, calibration, agreement with a reference, field validation, open files & specifications, calibration, agreement & HardwareX template, GUM \cite{jcgm2008gum} & measurement science \\
\midrule
Laboratory and simulation science (materials; modelling and simulation) & sample or model, protocol, observables, calibration against known values, uncertainty, open data & protocol, calibration & GUM \cite{jcgm2008gum} & measurement science \\
\midrule
Data resource or benchmark & collection protocol, ethics and licence, curation, quality checks, baselines, deposit & protocol, ethics, data quality, deposit with identifier & none named & data descriptor \\
\midrule
Restructured draft & reading the base draft, problem tree, hypotheses, experiments, section approval, writing & quote or unclear mark per element, approval per section & none & none \\
\bottomrule
\end{tabular}
\end{table}

\section{Case Study Design}\label{sec:experimental-setup}

\label{sec:framework-in-use}

The assessment of Section~\ref{sec:results-and-discussion} reads this paper's own workspace. This section shows the framework on a second, real workspace, which illustrates the stages and provides evidence for two of the four criteria of the reading, gating and inspectable state; anchoring and tutoring are read on the paper's own workspace and on the recorded tutor threads. The workspace belongs to a physics-informed forecasting study in building energy. It is a single case, so it shows the stages, their artefacts and their recorded decisions; it does not evaluate the study it supports. Every screenshot in this section was taken from the framework's dashboard, run on a copy of that workspace; the study's title, its authors, its target venue and local paths are masked in the captured pages, and nothing else was altered.

To read the case, the dashboard groups the production cycle into tabs. Table~\ref{tab:framework-stages} pairs each stage with the tab that shows it and the file that feeds it. Each row is a design fact: the tab reads that file, and what the tab shows can be checked against it.

\begin{table}[!htbp]
\caption{Stages of the production cycle, the dashboard tab for each one, and the file that feeds it.}\label{tab:framework-stages}
\footnotesize
\renewcommand{\arraystretch}{1.12}
\begin{tabular}{>{\raggedright\arraybackslash}p{0.13\linewidth}>{\raggedright\arraybackslash}p{0.17\linewidth}>{\raggedright\arraybackslash}p{0.33\linewidth}>{\raggedright\arraybackslash}p{0.26\linewidth}}
\toprule
\textbf{Stage} & \textbf{Dashboard tab} & \textbf{Feeding file} & \textbf{Design role} \\
\midrule
Progress & Pipeline and Progress & phase and gate records & shows the status of each phase and gate \\
\midrule
Idea and profile & Idea & \mbox{\nolinkurl{.papersmith/idea_brief.json}} & shapes candidate topics before a proposal exists \\
\midrule
Paper type & Paper Type & \mbox{\nolinkurl{.papersmith/paper_type.json}} & fixes the reporting line the paper must follow \\
\midrule
Proposal and model & Concept Map and Model & proposal revision, \mbox{\nolinkurl{model_spec.json}} & exposes contributions, hypotheses and equations as data \\
\midrule
Experiments & Experiments & protocol versions, \mbox{\nolinkurl{implementations/*/Results/}} & lists the declared protocol and the proof-of-concept path \\
\midrule
Novelty & Novelty and Findings & \mbox{\nolinkurl{novelty_gate.json}}, \mbox{\nolinkurl{manuscript_graph.json}} & records the gate decision and traces topic to conclusions \\
\midrule
Atlas & Graph Atlas & \mbox{\nolinkurl{atlas.json}}, \mbox{\nolinkurl{atlas.manuscript.json}} & draws the proposal inside the state-of-the-art atlas \\
\midrule
Sections & Paper Sections & section contract files & opens each section against its contract \\
\midrule
Review & PDF Preview & compiled manuscript & shows the paper as it currently compiles \\
\midrule
History & AI History & \mbox{\nolinkurl{.papersmith/ai-history/}} & lists decisions and sessions per phase \\
\midrule
Audit & Smith Doctor & workspace checks & reports framework health and drift \\
\bottomrule
\end{tabular}
\end{table}

Four tabs do not depend on the workspace's content. The Archify Flow tab draws the framework's own architecture, the Agents Office tab shows which agents are working, and the Artifacts tab browses the files already listed in Table~\ref{tab:framework-stages}. The Telemetry and Costs tab, with the final judge, the journal search, the style meter and the detail of the AI History, is read at the end of the walk on the workspace of this paper, where those views hold its records.

\subsection{A walk through the case, stage by stage}

\begin{figure}[H]
\centering
\includegraphics{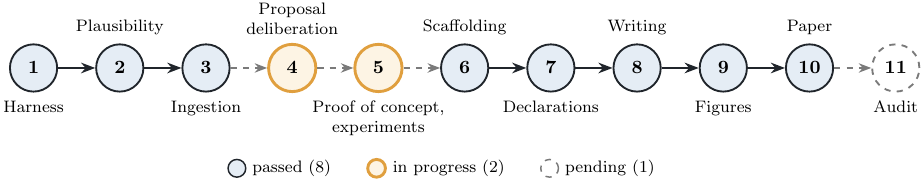}
\caption{Stage line of the Pipeline and Progress tab for the anonymized workspace, redrawn from the state the tab showed at capture: the eleven phases with their status. Solid arrows join consecutive passed phases; dashed arrows touch a phase in progress or pending.}\label{fig:ui-pipeline}
\end{figure}

The walk starts at the entry view of the dashboard, which lists the active proposal revision, five of six review gates passed and a compiled manuscript of 32 pages. Its stage line (Figure~\ref{fig:ui-pipeline}) shows eight phases passed, two in progress and one pending. The two phases in progress are proposal deliberation (Phase~4) and proof of concept (Phase~5), while the scaffolding, writing, figure and compilation phases that follow them are marked as passed. The board therefore does not draw a straight line: it shows that the proposal kept being revised after the manuscript was first written, and that the proof of concept of the current protocol is still open. Section~\ref{sec:case-design} explains how an earlier proof of concept was approved.

\begin{figure}[!tbp]
\centering
\textbf{(a)}\\[0.5ex]
\includegraphics[width=0.728\textwidth]{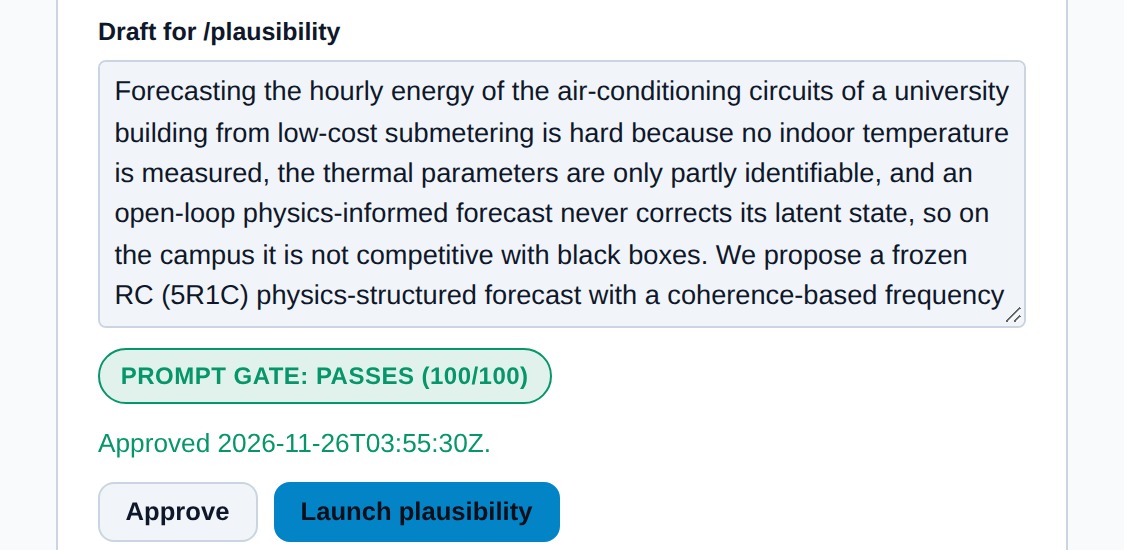}\\[1.5ex]
\textbf{(b)}\\[0.5ex]
\includegraphics[width=0.728\textwidth]{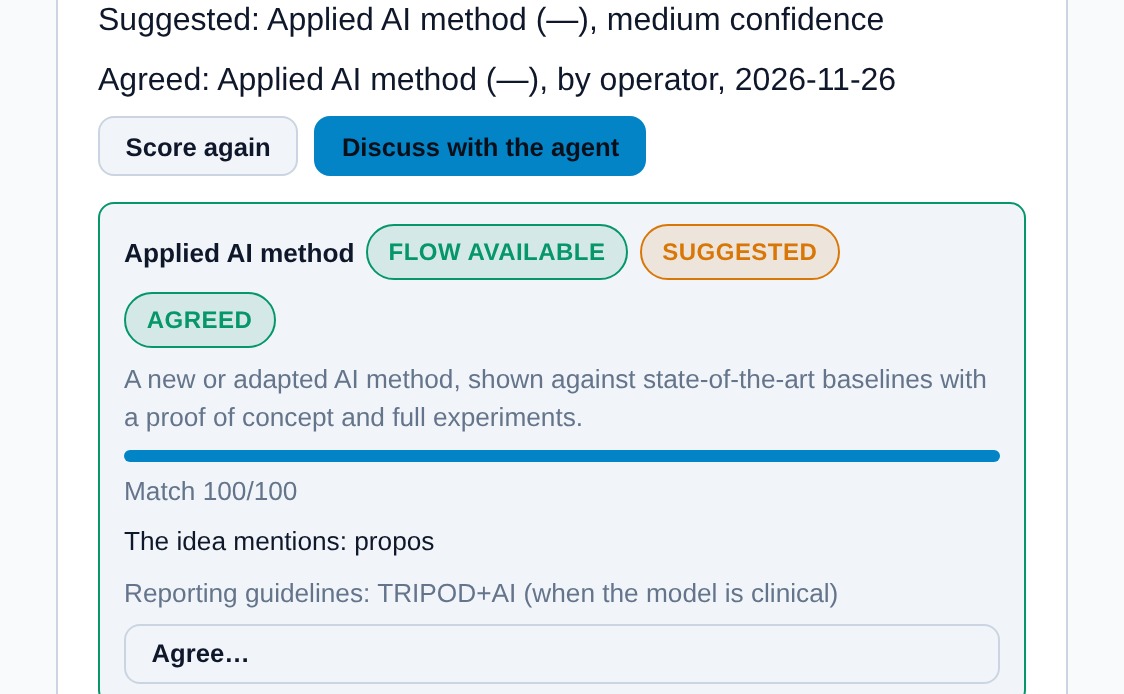}
\caption{Two stages before the proposal. (a) Idea tab, sixth step: the draft for plausibility, its prompt gate and the researcher's approval. (b) Paper Type tab: the suggested type, the type the researcher agreed to, and the card of that type with its match score and reporting guideline. Labels such as H1 (hypothesis), r22 (proposal revision), E14 (experiment) or Ec.~34 (equation) in this and later screenshots are the dashboard's own identifiers, and Spanish strings are the researcher's own words.}\label{fig:ui-idea-type}
\end{figure}

Before a proposal exists, the Idea tab leads the researcher through six steps (sources, profile, experience, interests, topics and draft) and ends in a draft of the problem and the proposal (Figure~\ref{fig:ui-idea-type}a). The draft passes a deterministic prompt gate and is approved by the researcher before plausibility is launched; the gate reads 100 of 100 and the approval carries its timestamp. The Paper Type tab then scores the accepted idea against the framework's catalogue of paper types (Figure~\ref{fig:ui-idea-type}b). The catalogue suggests a type with its confidence, and the researcher agrees to one; here the suggestion and the agreement are both the applied AI method line, and the cards name the reporting guideline of their line, such as TRIPOD+AI or PRISMA 2020.

\begin{figure}[!tbp]
\centering
\includegraphics[width=\textwidth]{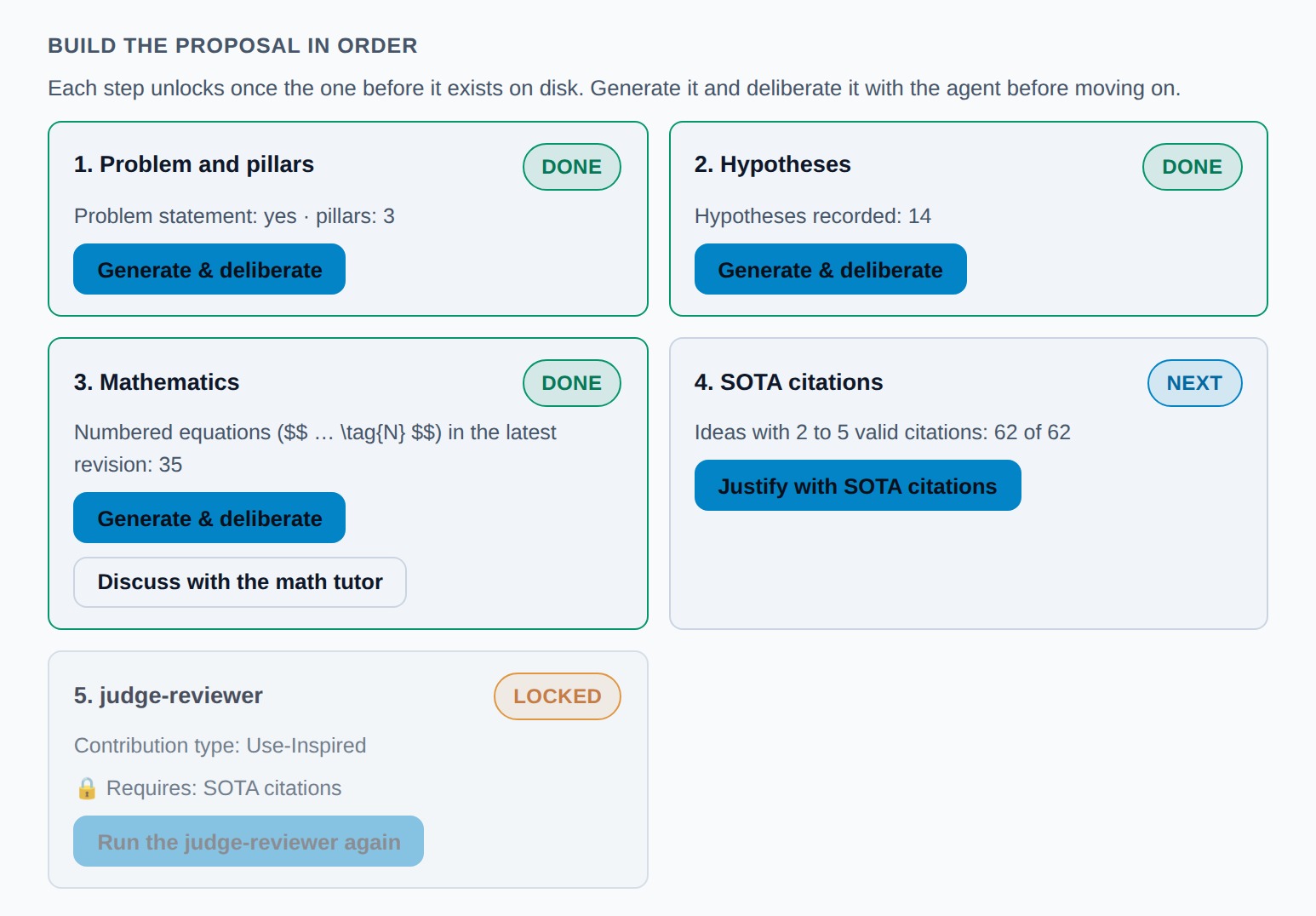}
\caption{Concept Map and Model tab (detail): the ordered steps that build the proposal (problem and contributions, hypotheses, mathematics, state-of-the-art citations, judge-reviewer), each with its own state.}\label{fig:ui-concept}
\end{figure}

Once the proposal exists, the Concept Map and Model tab shows its published revision as text and builds it in order (Figure~\ref{fig:ui-concept}). Each step unlocks only when the one before it exists on disk: the problem and its three contributions, the fourteen hypotheses and the thirty-five numbered equations of the latest revision are done. The state-of-the-art citations step is next, and the judge-reviewer step stays locked until it is done.

\begin{figure}[!tbp]
\centering
\includegraphics{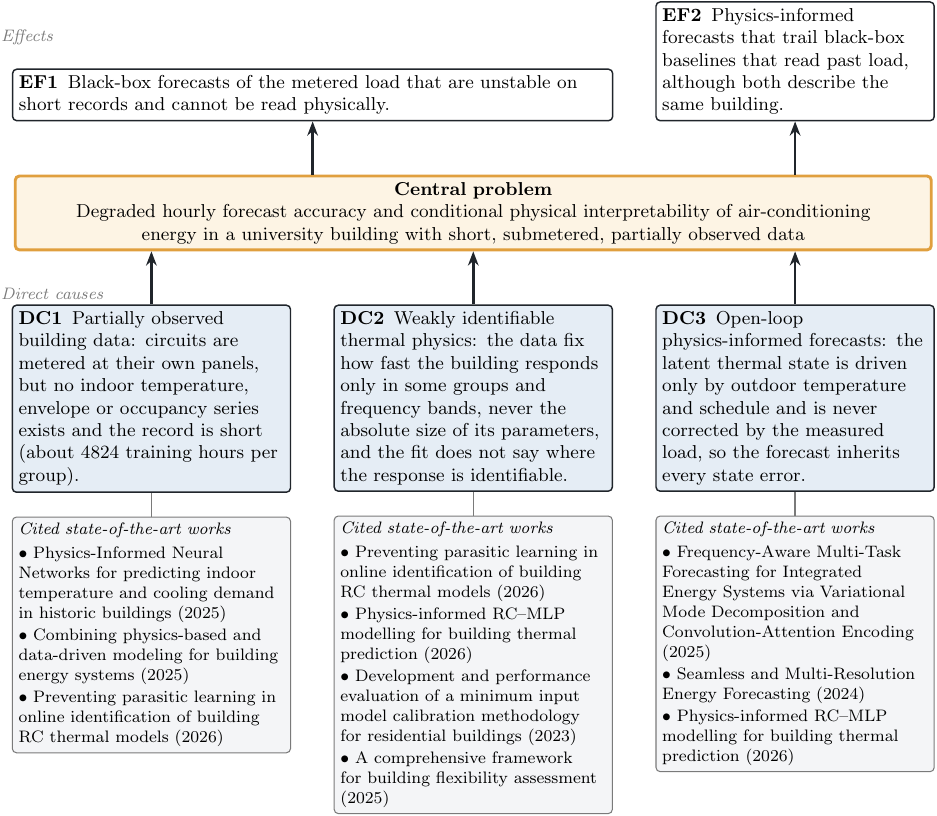}
\caption{Problem tree of the anonymized workspace, redrawn from the files behind the Concept Map and Model tab (proposal revision r22): the central problem, its three direct causes, the two effects, and the state-of-the-art works the tab cites for each cause, with title and year. The tab also shows, for each work, a one-line reading and its verbatim quote.}\label{fig:ui-problem-tree}
\end{figure}

\begin{figure}[!tbp]
\centering
\includegraphics{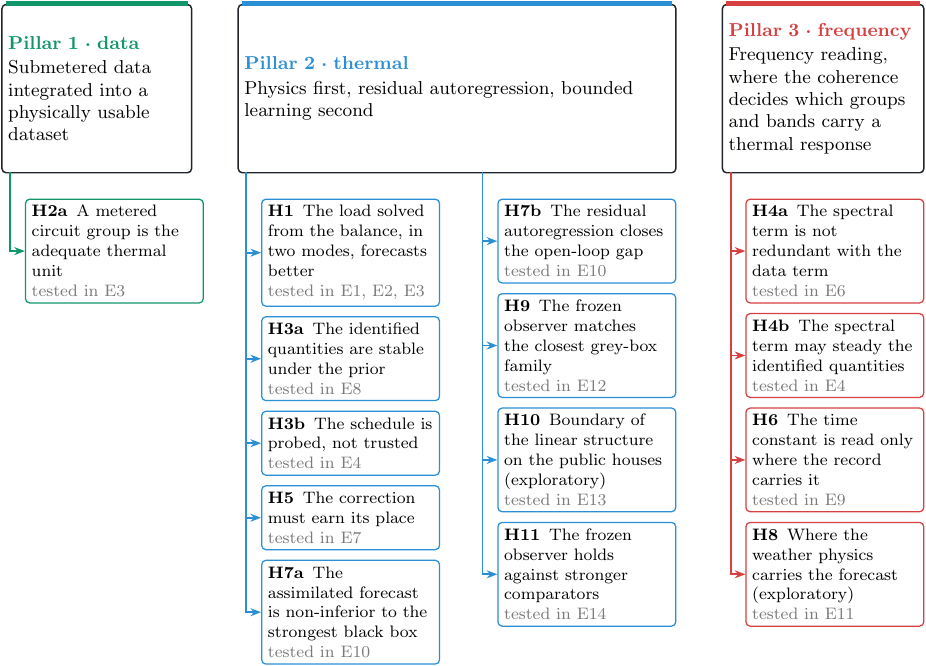}
\caption{Pillars and hypotheses tree of the anonymized workspace, redrawn from the files behind the Concept Map and Model tab (proposal revision r22): the three pillars of the proposal, an arrow to each of the fourteen hypotheses a pillar supports, and the experiments that test each hypothesis.}\label{fig:ui-hypotheses}
\end{figure}

Below the build steps, the same tab lays out the reasoning that those steps produce. The problem tree states the direct causes of the central problem, three in this workspace, and attaches to each cause the state-of-the-art works that document it, each with its year, a one-line reading and the verbatim quote that supports it; Figure~\ref{fig:ui-problem-tree} redraws the tree from the workspace files, with the title and year of each cited work. The pillars and hypotheses tree then draws an arrow from each of the three pillars of the proposal to every hypothesis it supports, with the proposal's own identifiers and the experiments that test each hypothesis (Figure~\ref{fig:ui-hypotheses}). Read together, the two trees let the researcher follow why a hypothesis exists: which cause it answers, which pillar carries it, and which prior work documents the cause. They are also the material that the mathematics tutor reads beside the concept map, so a tutor turn can point at a named cause, pillar or hypothesis instead of at the proposal as a whole.

For the tutors, the anonymized workspace holds no session, so Figure~\ref{fig:tutor-turn} shows one recorded turn of the mathematics tutor from a third workspace of the same group, a quantum machine-learning proposal, shown with its owners' consent, translated from Spanish and abridged. The turn records what the dashboard's tutor panel returns each time: a reply with one hint that withholds the answer, one question, an assessment of understanding that quotes the researcher and names the gaps, the link to the novelty of the proposal, and the next step. Here the researcher has only asked what a term means, so the assessment is at its lowest level and states that there is no evidence of understanding yet.

\begin{figure}[!tbp]
\centering
\fbox{\begin{minipage}{0.96\textwidth}\footnotesize\setstretch{1.0}
\textbf{Researcher.} Hi, can you explain what DRU is?\\[0.6ex]
\textbf{Tutor, reply.} DRU means data re-uploading, the central idea of this proposal's circuit. Instead of encoding the input vector $x$ into the qubits once, the circuit re-introduces it in each of the $L$ layers, with trainable blocks in between: $U(x,\theta,\beta)=\prod_{l=1}^{L} W_l(\theta_l)\,S_l(x,\beta_l)$. [\ldots] \emph{Hint, without giving the answer yet:} take one qubit and $L=1$; after $R_y(x)$ the state is $\cos(x/2)|0\rangle+\sin(x/2)|1\rangle$, so any expectation value you measure is built from products of two of these amplitudes.\\[0.6ex]
\textbf{Tutor, question.} If you upload $x$ twice on the same qubit ($L=2$), which frequencies of $x$ (terms $\cos(kx)$, $\sin(kx)$) can appear in $\langle Z\rangle$ that did not appear with $L=1$?\\[0.6ex]
\textbf{Assessment.} Level 0, no evidence: ``First turn. The reader only asked [what DRU is]. They have not yet stated or derived anything about the mathematics.'' Gaps: identifying the encoding block and the trainable block as separate parts; connecting the $L$ repetitions of the encoding with the Fourier frequencies available in $\langle Z\rangle$.\\[0.6ex]
\textbf{Link to the novelty.} The proposal claims that each re-upload of $x$ adds one more frequency, so expressivity grows with $L$ on only four qubits; seeing that one upload gives only frequency 1 is the first half of that argument.\\[0.6ex]
\textbf{Next step.} Write out the single-qubit circuit with $L=2$ on paper, find the highest frequency $k$ that can appear, and upload a photo of the work.
\end{minipage}}
\caption{One recorded turn of the mathematics tutor (third workspace, translated and abridged): reply with a hint, question, assessment of understanding with its gaps, link to the novelty, and next step.}\label{fig:tutor-turn}
\end{figure}

\begin{figure}[H]
\centering
\includegraphics{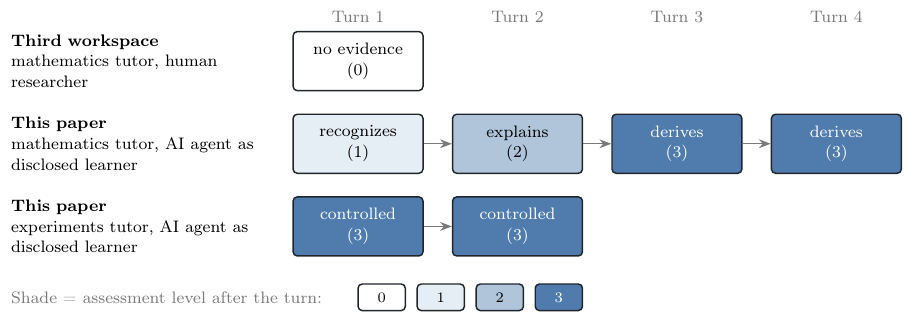}
\caption{Recorded tutor threads, one row per thread and one box per tutor turn. Each box carries the tutor's own assessment after that turn: of the learner's understanding for the mathematics tutor, and of the design's maturity for the experiments tutor. The first row is the human turn of Figure~\ref{fig:tutor-turn}.}\label{fig:tutor-threads}
\end{figure}

To exercise the tutors beyond one turn, the authors ran both of them on this paper's own workspace through the same tutor module that the dashboard calls, and kept the threads it recorded. The learner's messages in these threads were written on 1 December 2026, during the revision of this paper, by the authors' AI coding agent (Claude Opus 5.5) acting as a learner under the authors' direction, not by a human researcher. The agent was asked to answer each question as a learner trying to understand the proposal, starting from a question and correcting itself when the tutor pointed out a gap. The improving trajectory was not scripted, and the error that held the fourth assessment was not planned. The tutor runs on a model of the same family, and the quality of the answers was not rated independently of the tutor. The threads therefore test the mechanism (that each turn returns a hint, a question and an assessment, and that the assessment changes as the answers change), not human learning. Figure~\ref{fig:tutor-threads} summarizes them. The mathematics tutor worked on the proposal's definitions of the unsupported-claim rate and the anchoring predicate, which are stated in the proposal revision and not in this paper. It raised its assessment from ``recognizes'' to ``explains'' to ``derives'' as the answers changed, and held it at ``derives'' when the fourth answer still treated a signed difference of two rates as a count. The experiments tutor, working on the significance test of the planned citation-provenance experiment, assessed the design itself at ``controlled'' in both turns and flagged that 22 matched claims leave the confirmatory test with little power, a risk the protocol names without quantifying.

\begin{figure}[!tbp]
\centering
\textbf{(a)}\\[0.5ex]
\includegraphics[width=\textwidth]{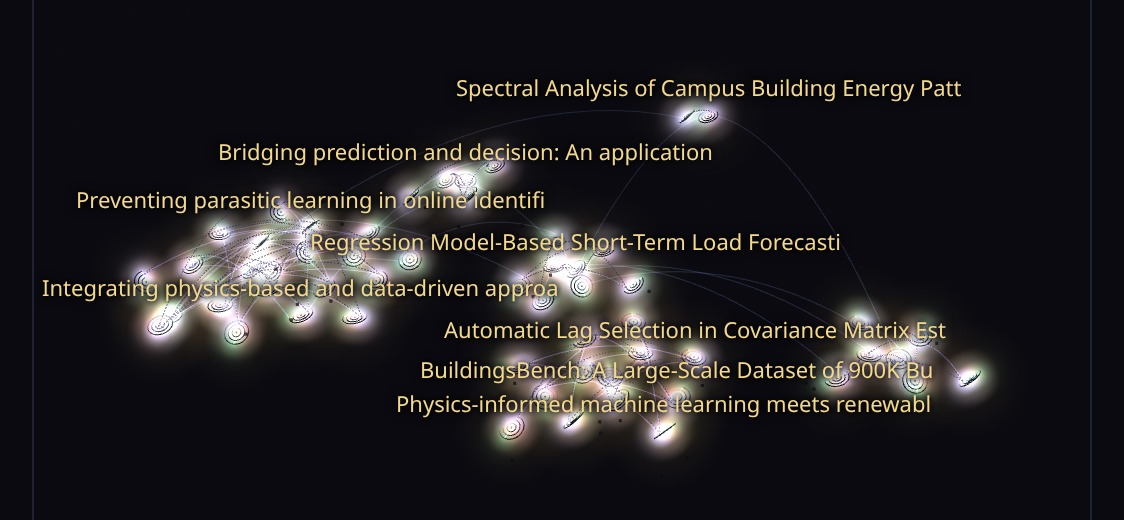}\\[1.5ex]
\textbf{(b)}\\[0.5ex]
\includegraphics[width=\textwidth]{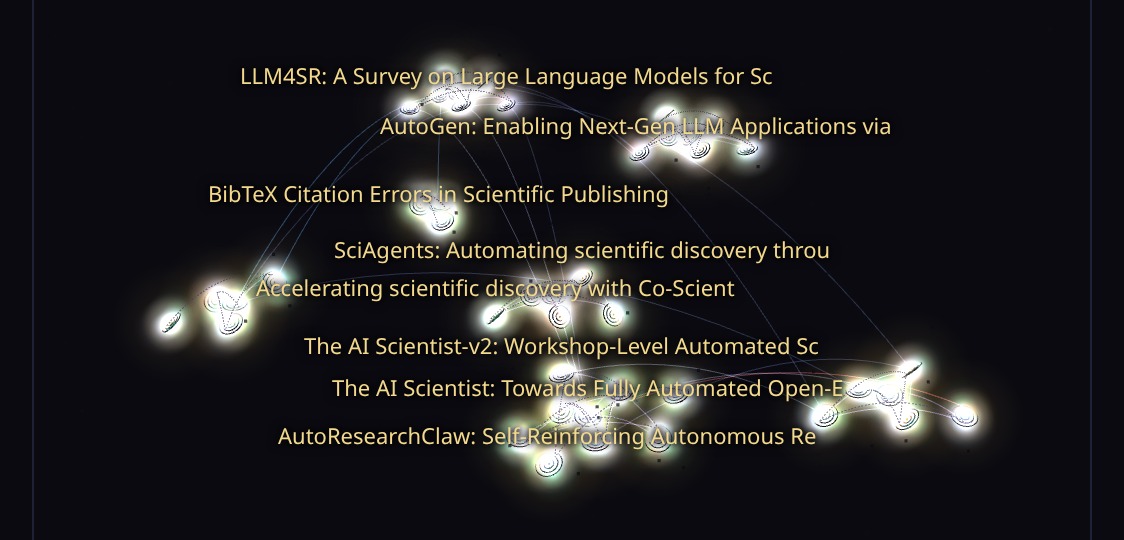}
\caption{State-of-the-art atlas with manuscript citations, as the Graph Atlas tab opens it. (a) The anonymized workspace. (b) This paper's own workspace. Detail of the constellation with the planets' names; the legend above the view, not shown, lists the families with their number of systems and the link types.}\label{fig:ui-atlas}
\end{figure}

Turning to the literature, the Graph Atlas tab draws the state-of-the-art atlas of the workspace (Figure~\ref{fig:ui-atlas}a). Each system is a group of planets, coloured by its family, and the links between systems carry a relation type (extends, supports, contradicts, addresses, shared family, yields). This atlas holds six families. The tab states that it leaves out none of the references the proposal cites, and that the thirteen references the manuscript cites are drawn only as placeholders, in a family of their own. Figure~\ref{fig:ui-atlas}b shows the same view for this paper's own workspace, which Figure~\ref{fig:atlas} later draws from the same file.

\begin{figure}[H]
\centering
\includegraphics[width=\textwidth]{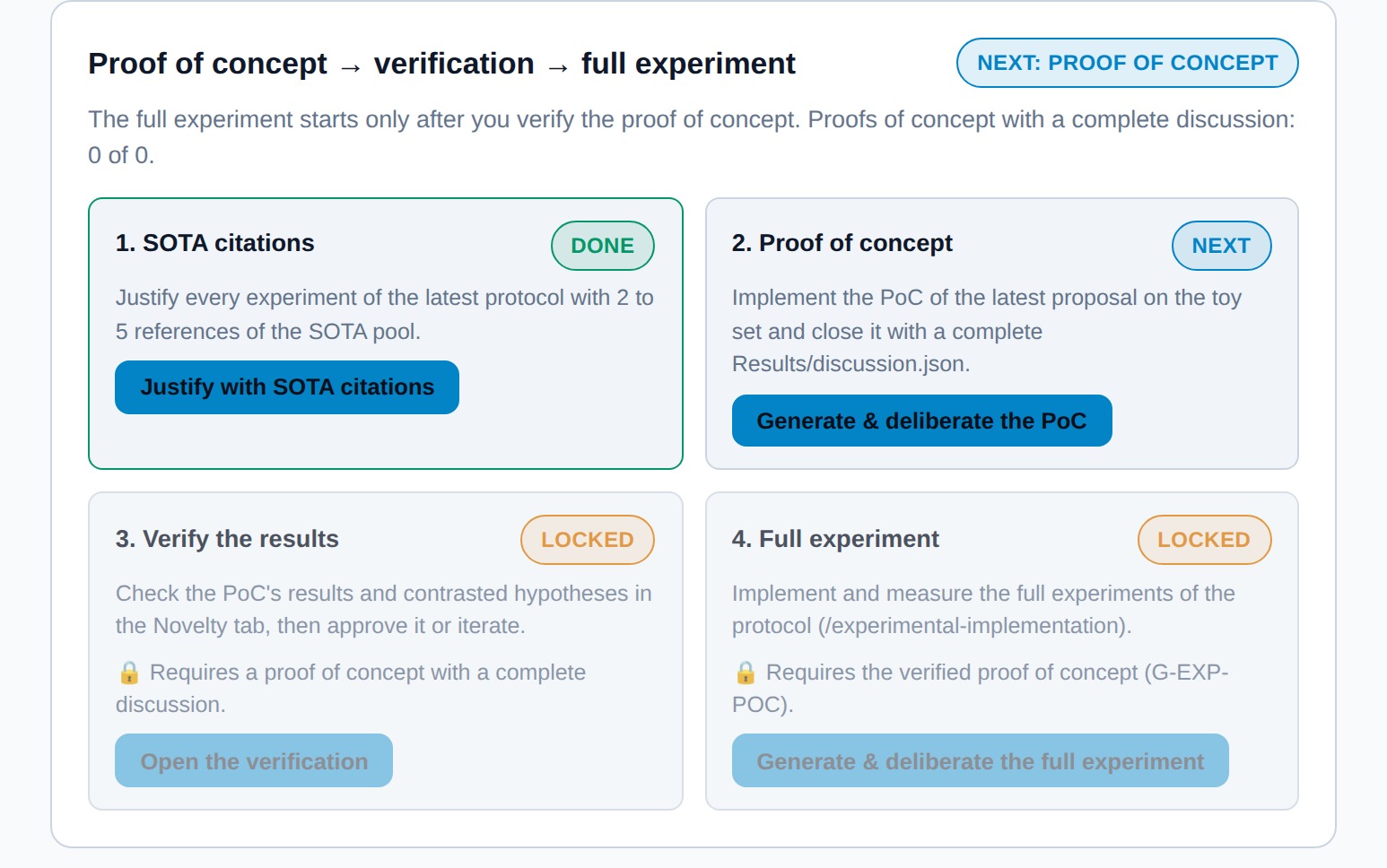}
\caption{Experiments tab (detail): the path from proof of concept to verification and full experiment, with the state of each step.}\label{fig:ui-experiments}
\end{figure}

On the experimental side, the Experiments tab orders the experimental work as proof of concept, verification and full experiment (Figure~\ref{fig:ui-experiments}). The full experiment starts only after the researcher verifies the proof of concept. The state-of-the-art citations of the protocol are done, the proof of concept is next, and verification and the full experiment are locked; the tab reports zero proofs of concept with a complete discussion. Below the path, the tab lists the current version of the experimental protocol, with its validation scheme and its fifteen planned experiments.

After the experiments, the Novelty and Findings tab carries the novelty gate, the last decision before writing. Its upper part is the manuscript summary graph (Figure~\ref{fig:ui-novelty}a), which places topic, problem and contributions, hypotheses, main state-of-the-art works, base and novelty mathematics, experiments, findings and conclusions in columns and draws the links between them. The graph also warns when its inputs have changed since it was written. Its lower part is the decision gate (Figure~\ref{fig:ui-novelty}b): it records the last decision with its date and actor, the researcher's rationale, and the four exits on offer (approve and proceed to writing, or iterate in experiments, in the proposal, or in plausibility). The gate is approved, and its rationale states which hypotheses the researcher took as supported and at which level.

\begin{figure}[!tbp]
\centering
\textbf{(a)}\\[0.5ex]
\includegraphics{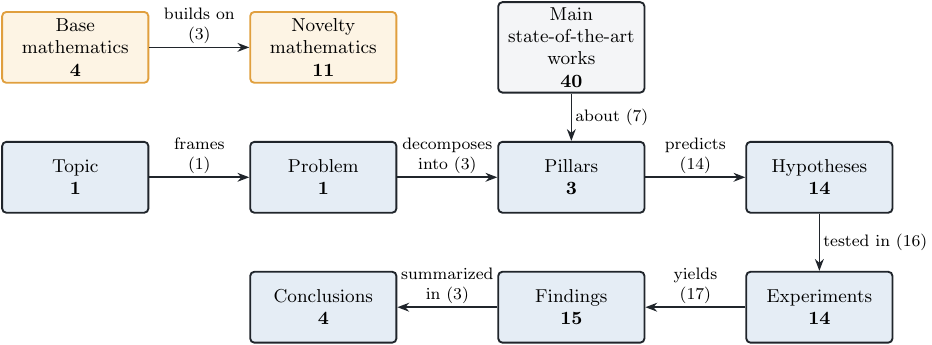}
\caption{Novelty and Findings tab (details). (a) The manuscript summary graph by layer, redrawn from its file: each box counts the nodes of one layer, from the topic to the conclusions, and each arrow counts the links of one kind; at capture the tab marked this graph as out of date. (b) The novelty decision gate, with the last decision, the researcher's rationale and the exits the gate offers.}\label{fig:ui-novelty}
\end{figure}

\begin{figure}[!tbp]
\ContinuedFloat
\centering
\textbf{(b)}\\[0.5ex]
\includegraphics[width=0.806\textwidth]{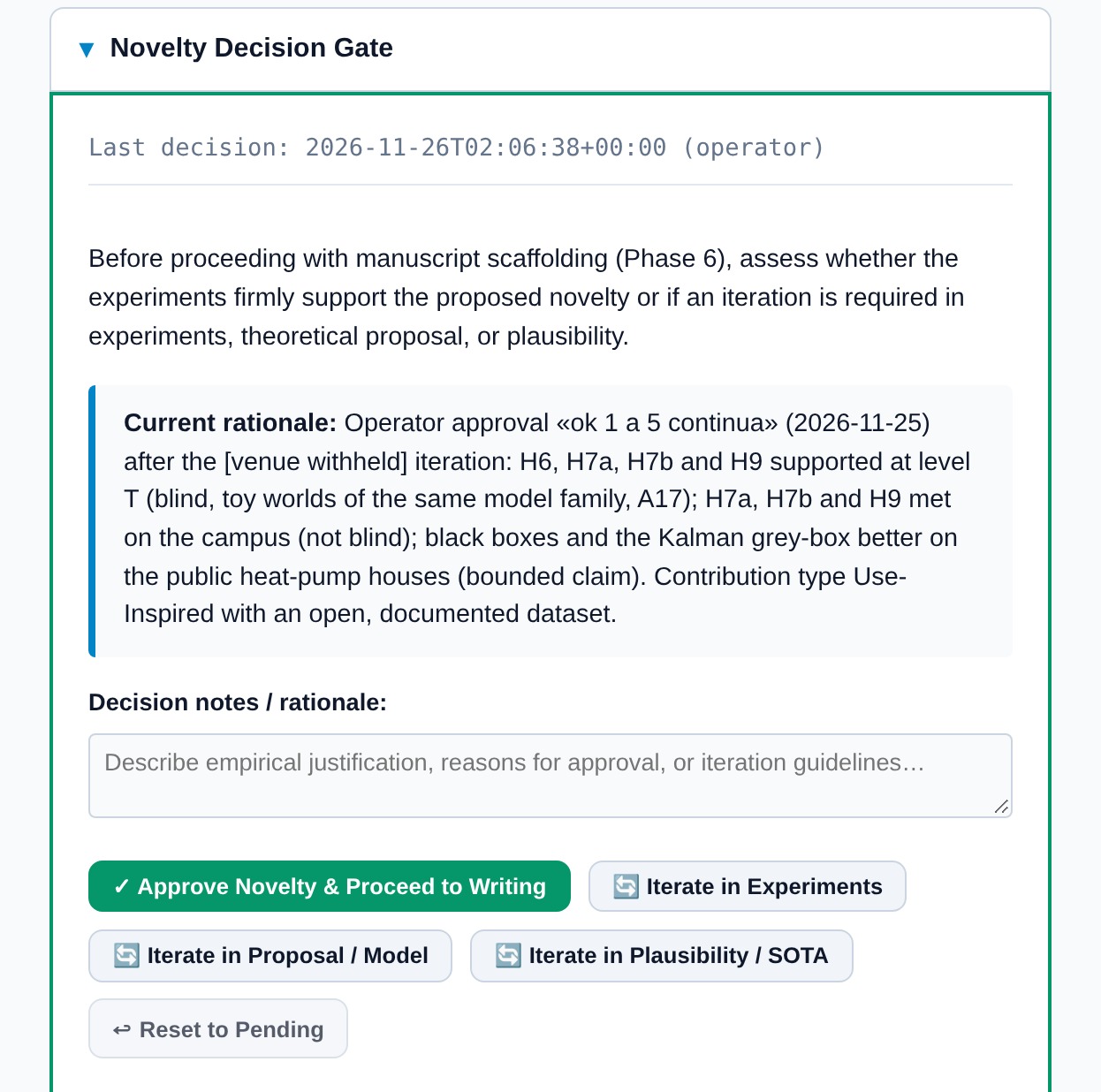}
\caption[]{Novelty and Findings tab (continued). (b) The novelty decision gate.}
\end{figure}

\begin{figure}[!tbp]
\centering
\textbf{(a)}\\[0.5ex]
\footnotesize
\begin{tabular}{llrrcc}
\hline
\textbf{Section} & \textbf{Contract file in \texttt{sections/}} & \textbf{Words} & \textbf{Citations} & \textbf{Figures} & \textbf{Status} \\
\hline
Materials and methods & \texttt{01-materials-and-methods.md} & 2,255 & 2 & yes & audited \\
Experimental setup & \texttt{02-experimental-setup.md} & 1,845 & 23 & yes & audited \\
Results and discussion & \texttt{03-results-and-discussion.md} & 3,000 & 4 & yes & audited \\
Limitations & \texttt{04-limitations.md} & 655 & 8 & -- & audited \\
Related work & \texttt{05-related-work.md} & 1,586 & 53 & -- & audited \\
Introduction & \texttt{06-introduction.md} & 1,217 & 19 & -- & audited \\
Conclusions & \texttt{07-conclusions.md} & 541 & 3 & -- & audited \\
Abstract & \texttt{08-abstract.md} & 247 & 0 & -- & audited \\
Title and keywords & \texttt{09-title-and-keywords.md} & 83 & 0 & -- & audited \\
Back matter & \texttt{10-back-matter.md} & 545 & 0 & -- & audited \\
\hline
\end{tabular}\\[2ex]
\normalsize\textbf{(b)}\\[0.5ex]
\includegraphics{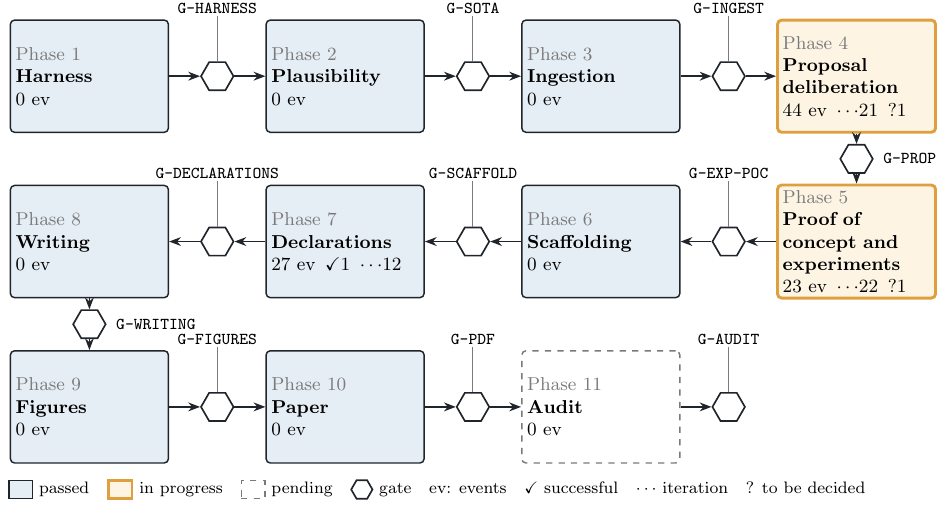}
\caption{(a) Paper Sections tab, transcribed: the ten canonical sections with each section's contract file, word count, APA citations, figures and audit status. (b) AI History tab, redrawn from the state it showed at capture: the eleven phases with their gates, and per phase the recorded events and the decisions taken with the agent by outcome.}\label{fig:ui-sections-history}
\end{figure}

Once writing starts, the Paper Sections tab lists the ten canonical sections, each with its contract file, its word count, its number of citations, whether it has figures, and its audit state (Figure~\ref{fig:ui-sections-history}a); all ten are audited. The AI History tab redraws the eleven phases with their gates and counts the decisions taken with the agent (Figure~\ref{fig:ui-sections-history}b). It counts fifty-five iterations and two decisions still to be taken, one in Phase~4 and one in Phase~5, which matches the two phases the progress view shows in progress.

\begin{figure}[!tbp]
\centering
\includegraphics[width=0.728\textwidth]{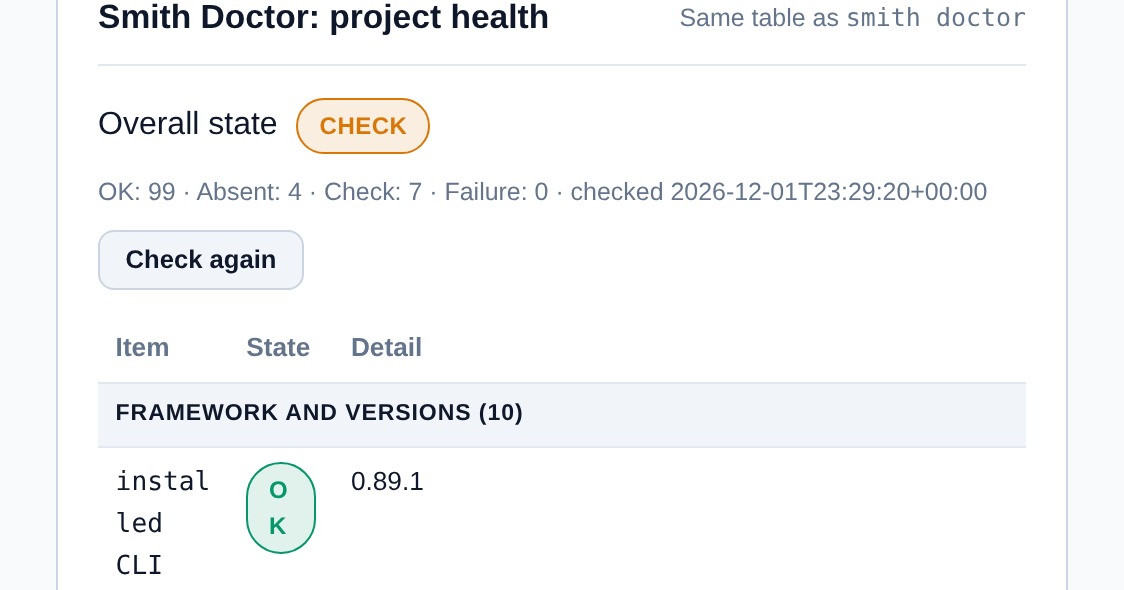}
\caption{Smith Doctor tab (detail): the overall state of the workspace checks and the first framework check.}\label{fig:ui-doctor}
\end{figure}

Two further tabs look at the workspace and the framework themselves. The Smith Doctor tab reports the health of the workspace (Figure~\ref{fig:ui-doctor}). It finds 99 items in order, 4 absent, 7 to check and no failure; the items to check include a workspace one release behind the installed kit and harness files that have drifted from their generators. The Archify Flow tab draws the framework's own commands, skills and agents and the files they exchange (Figure~\ref{fig:ui-archify}, which shows every phase of the diagram in six parts), so the stages of Figure~\ref{fig:ui-pipeline} can be traced to the component that runs each one.

\begin{figure}[!tbp]
\centering
\textbf{(a)} Phases 1--3: harness, idea shaping, plausibility and paper type, ingestion\\[0.5ex]
\includegraphics[width=\textwidth]{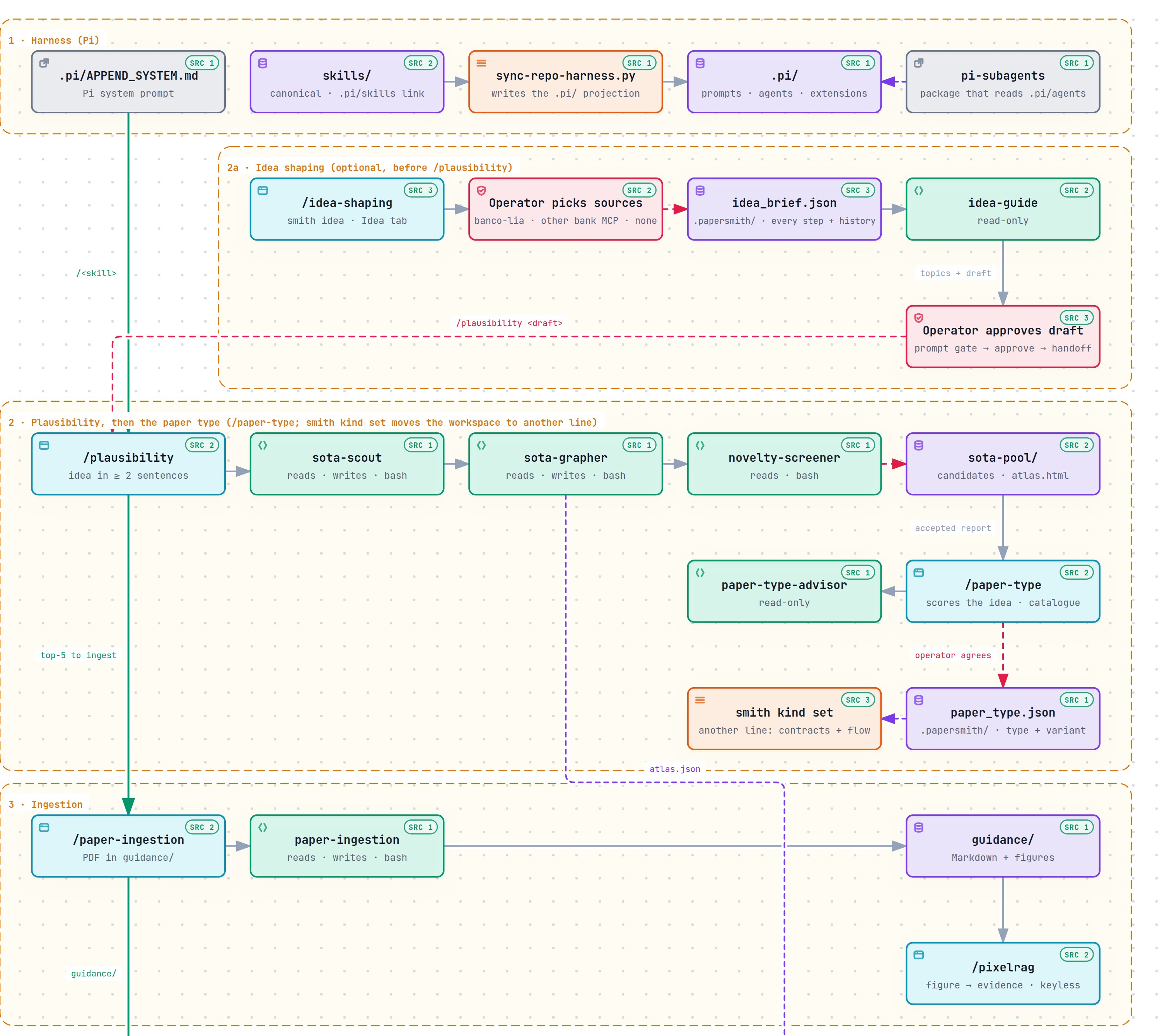}\\[0.2ex]
\textbf{(b)} Phase 4: proposal deliberation and the ordered proposal steps\\[0.5ex]
\includegraphics[width=\textwidth]{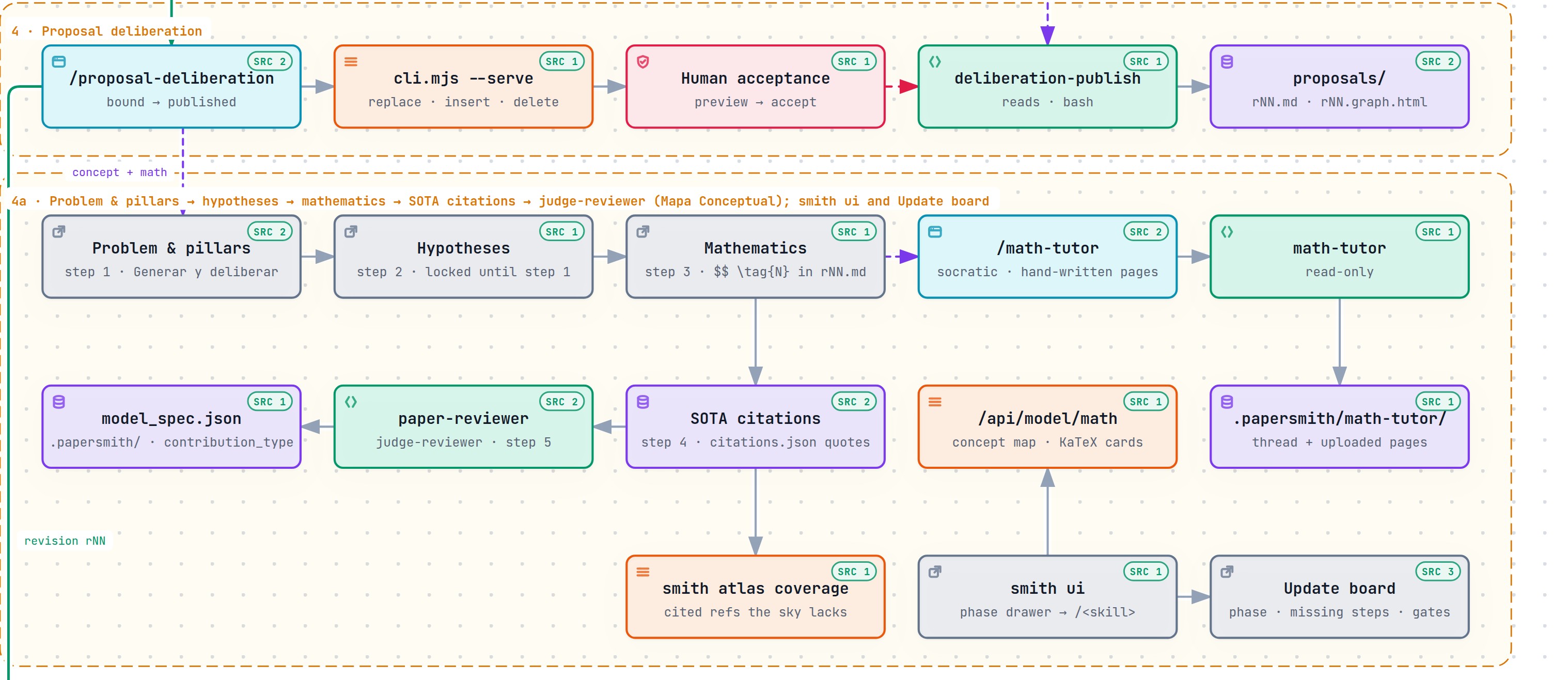}
\caption{Archify Flow tab: the framework's commands, skills, agents and files, phase by phase (parts a--f). Each box is a command, a subagent, an artefact on disk, a human gate, a CLI step or part of the harness, as the legend at the end of part f decodes; arrows show what passes between them.}\label{fig:ui-archify}
\end{figure}

\begin{figure}[!tbp]
\ContinuedFloat
\centering
\textbf{(c)} Phase 5: protocol, datasets, replication, proof of concept and its verification, full experiments, credentials, remote launch and findings\\[0.5ex]
\includegraphics[width=\textwidth]{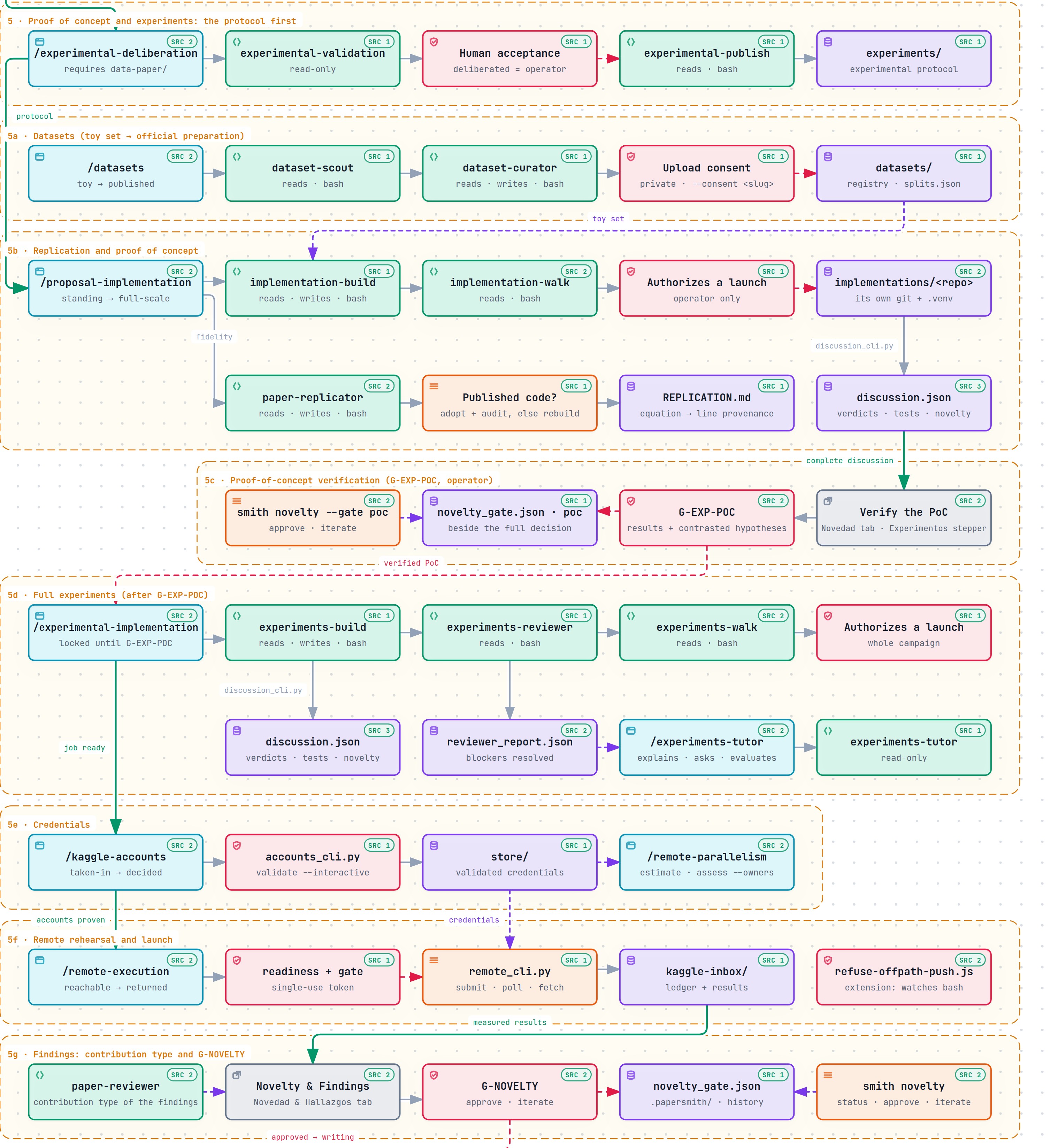}\\[1.5ex]
\textbf{(d)} Phases 6--7: scaffolding and declarations\\[0.5ex]
\includegraphics[width=\textwidth]{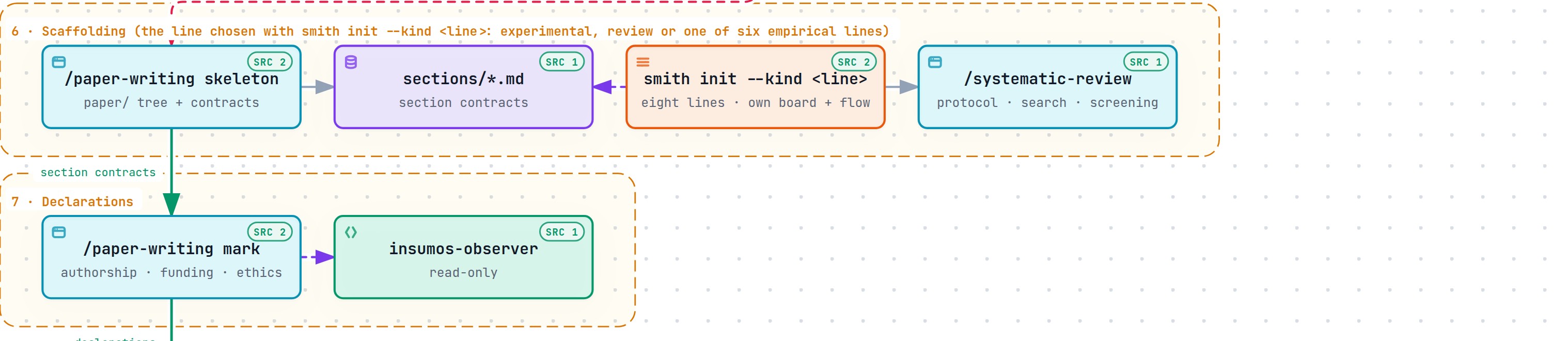}
\caption{Archify Flow tab (continued): parts c and d.}
\end{figure}

\begin{figure}[!tbp]
\ContinuedFloat
\centering
\textbf{(e)} Phases 8--9: writing, figures and grounding\\[0.5ex]
\includegraphics[width=\textwidth]{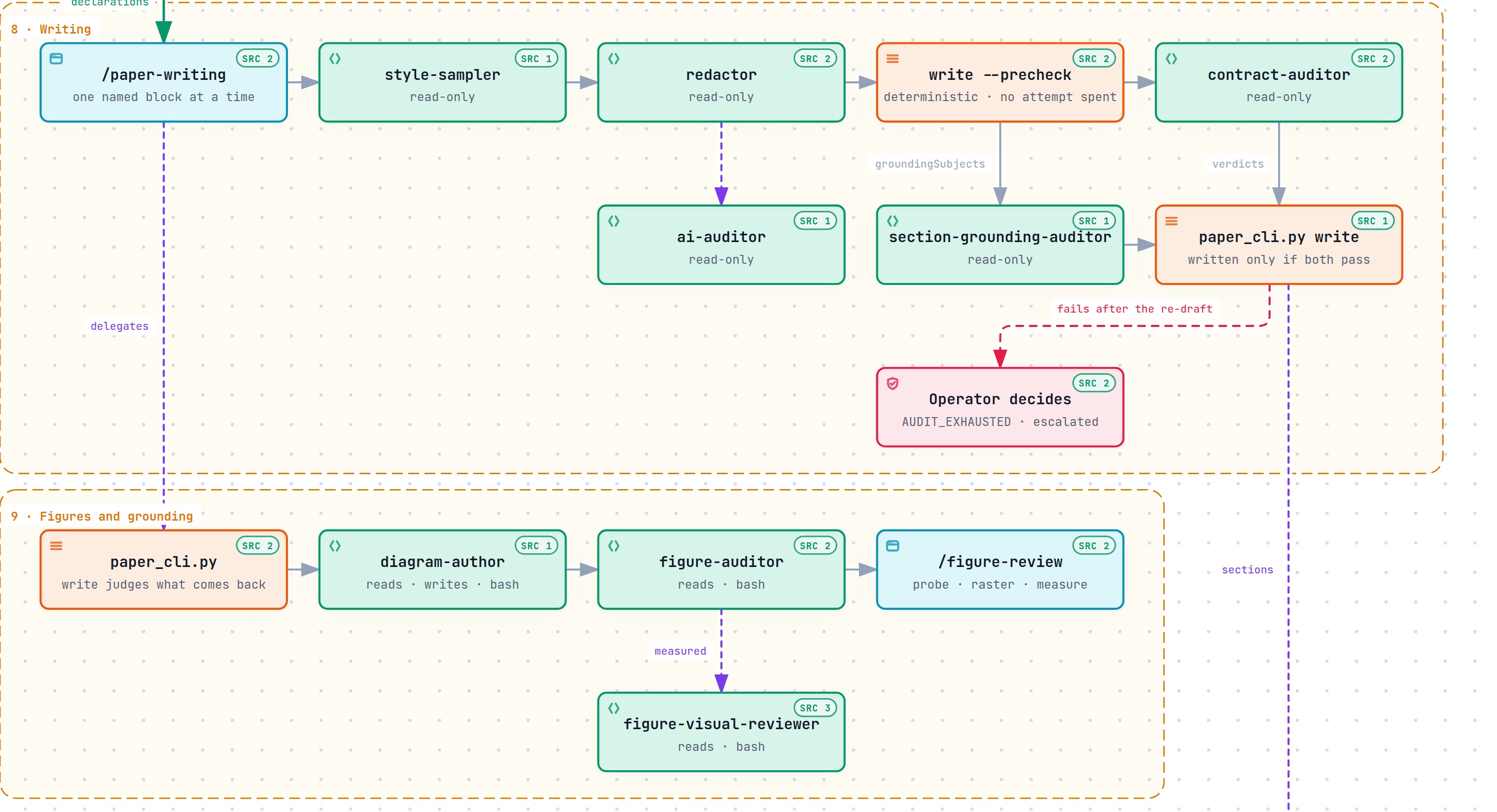}\\[1.5ex]
\textbf{(f)} Phases 10--11: paper, journal choice and translation, audit, and the legend of the diagram\\[0.5ex]
\includegraphics[width=\textwidth]{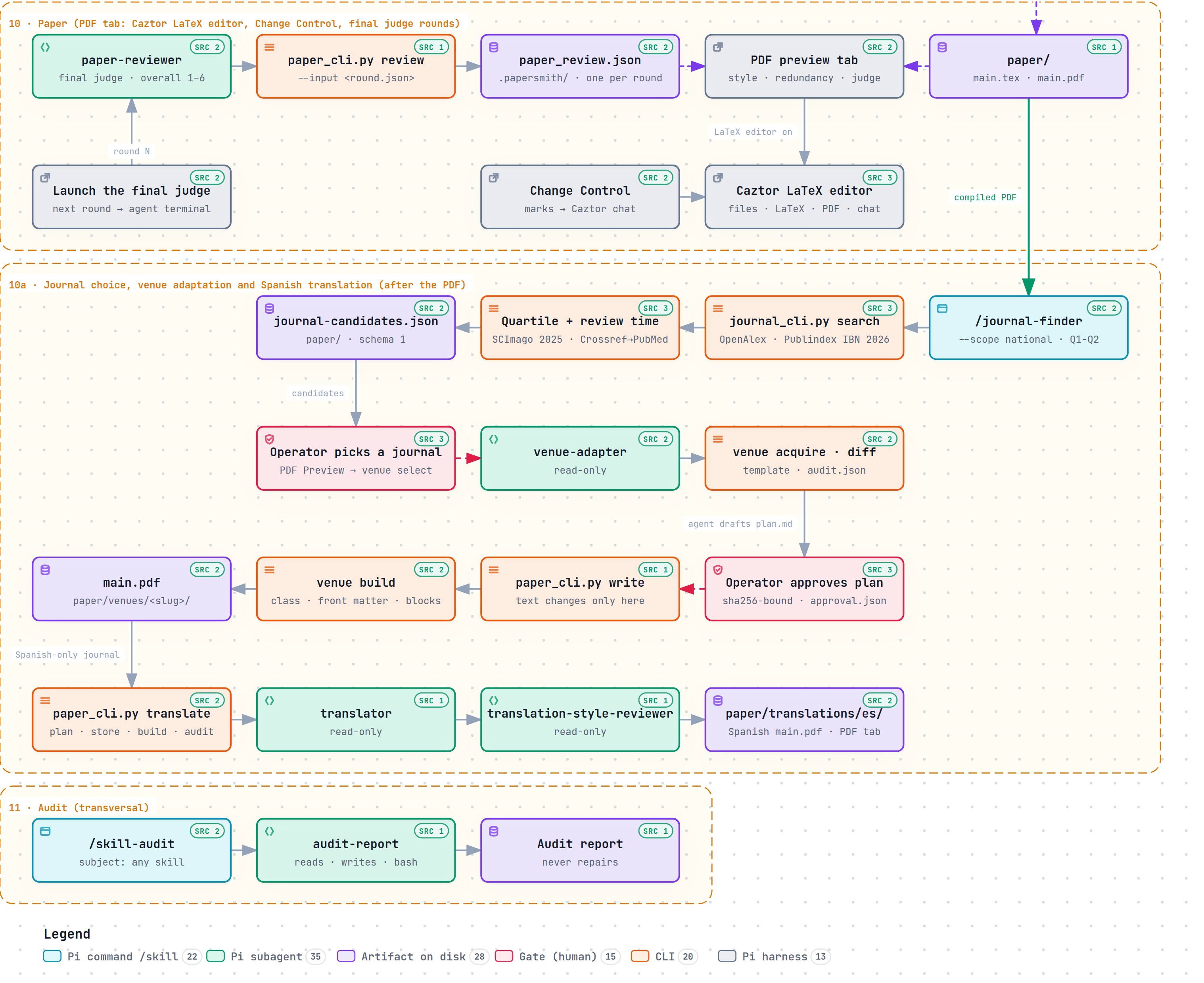}
\caption{Archify Flow tab (continued): parts e and f.}
\end{figure}

\begin{figure}[!tbp]
\centering
\textbf{(a)}\\[0.5ex]
\includegraphics[width=\textwidth]{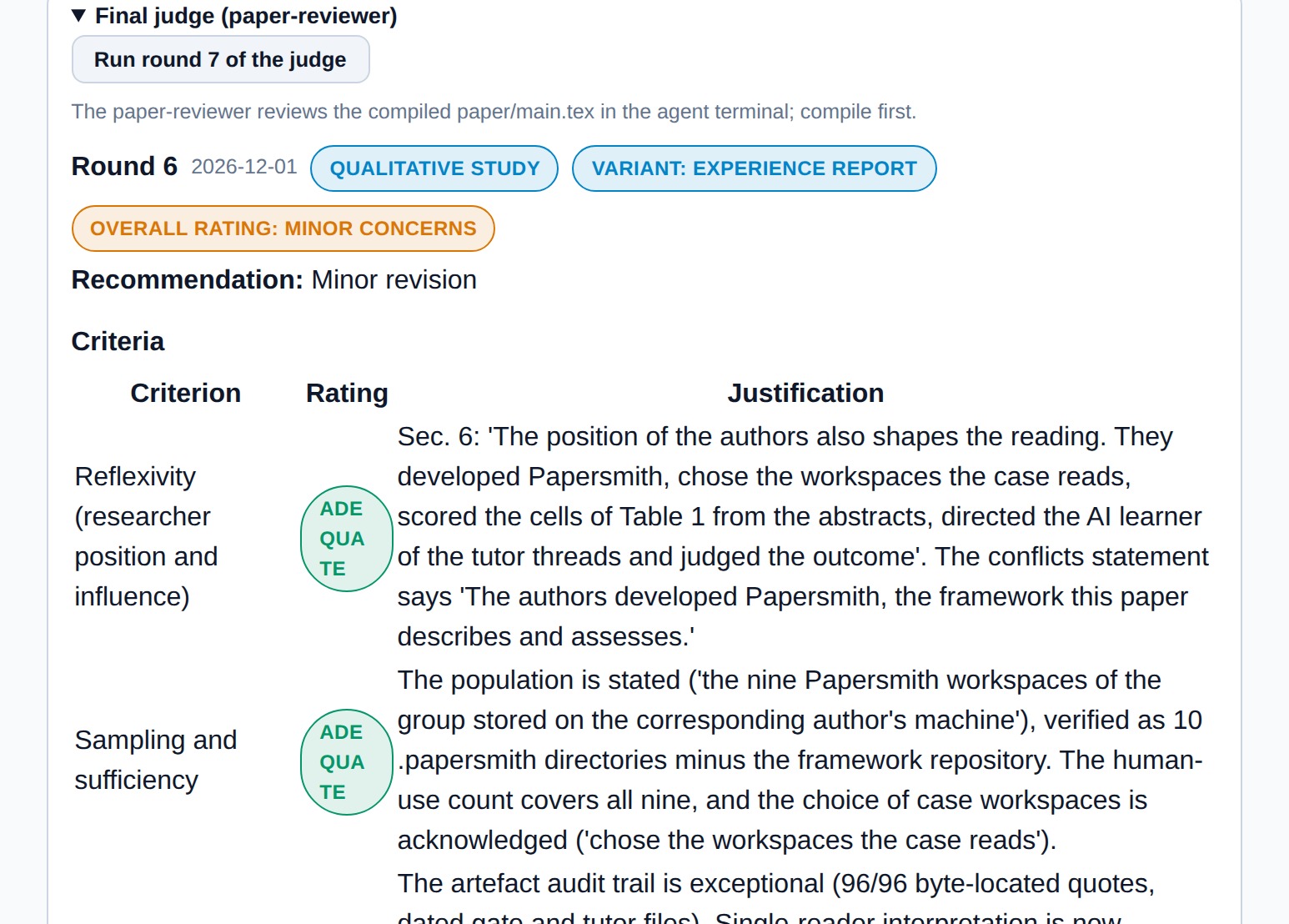}\\[1.5ex]
\textbf{(b)}\\[0.5ex]
\includegraphics[width=0.867\textwidth]{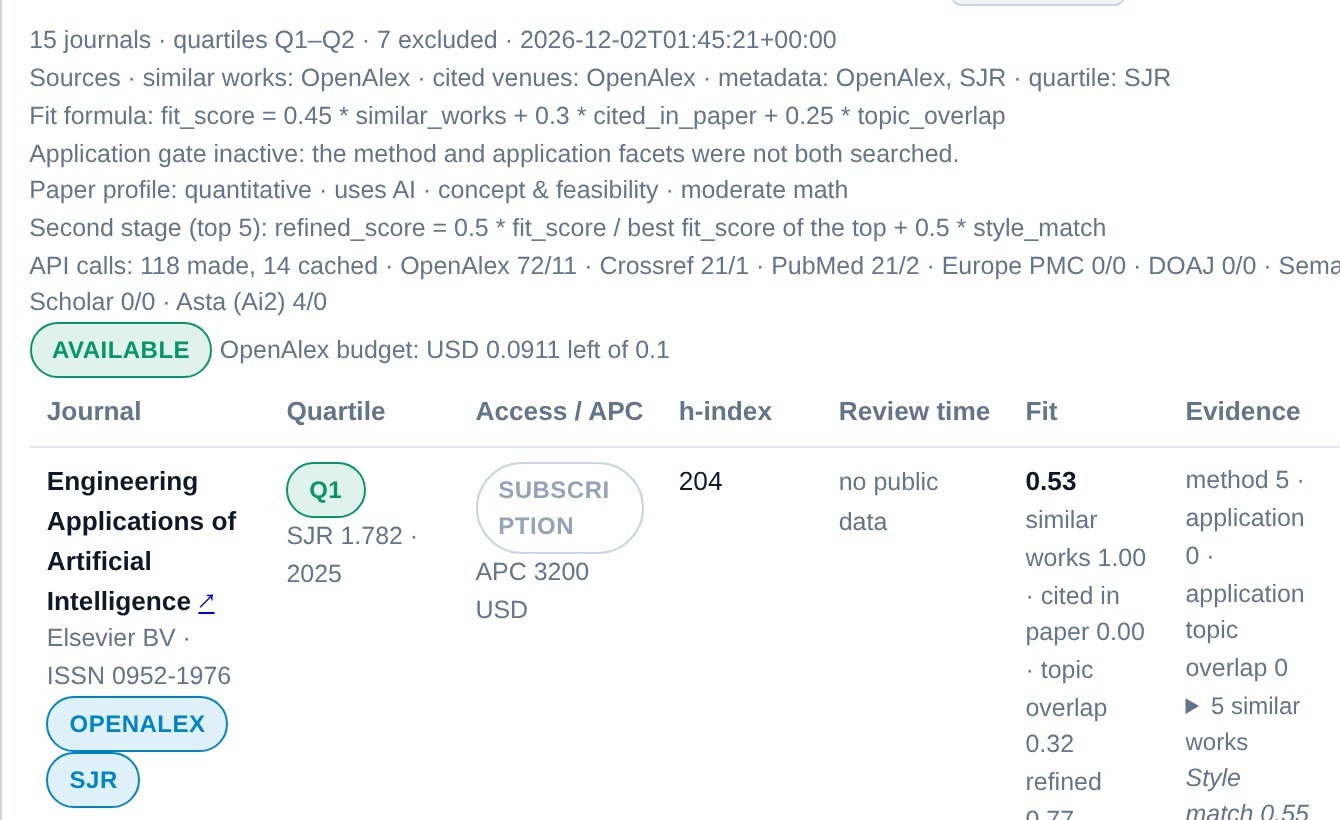}
\caption{PDF Preview tab of this paper's workspace (details). (a) The final judge: round~6 on the qualitative-study rubric, with the rating and justification of each criterion. (b) Suggested journals: the search summary, the fit formula and the first ranked journal.}\label{fig:ui-judge-journals}
\end{figure}

The last four views are read on this paper's own workspace, where they hold its own records. The PDF Preview tab shows the compiled manuscript and, below it, the final judge (Figure~\ref{fig:ui-judge-journals}a). The judge reviews the compiled paper on the rubric of its paper type. For this paper, round~6 applies the qualitative-study rubric in its experience-report variant, rates each criterion with a justification that quotes the paper, and recommends a minor revision. Of its nine criteria, eight are rated adequate and one, analytic rigour, is rated limited: the judge accepts the audit trail of byte-located quotes and dated gate and tutor files, but notes that the comparison of Figure~\ref{fig:comparison} was scored by a single reader with no independent human check. The round then lists seven ranked items and three revisions, each naming the change it asks for, such as bounding the Conclusions to what the records show or having a co-author score the comparison independently. The earlier rounds stay below it, so the trajectory of the review can be read; rounds~1 to~4 were scored on the machine-learning rubric, from reject to borderline reject, before the paper changed type, and rounds~5 and~6, on the qualitative-study rubric, both recommend a minor revision. The judge never edits the manuscript: the researcher reads each item and decides which revisions to make.

The same tab searches for journals that publish work like the paper (Figure~\ref{fig:ui-judge-journals}b). It ranks fifteen Q1--Q2 journals from OpenAlex and SJR with a declared fit formula and the evidence behind each score, and it states that nothing is ever submitted. The fit combines three signals: how many works similar to the paper a journal has published, how many of the works the paper cites appeared in it, and how far its topics overlap with those of the paper. A second stage re-orders the first five by how well ten recent articles of each journal match the paper in topic, research approach, contribution kind, AI use and mathematical depth, and the tab warns that these profiles are lexical cues to be checked by reading the sampled articles. In this search, thirteen of the fifteen journals are Q1 and two are Q2, seven more fell outside the quartile range, and the record notes that one literature service did not answer within its deadline and that OpenAlex was searched as usual. The ranking is a starting point that the researcher judges: the first suggestions, Engineering Applications of Artificial Intelligence and IEEE Robotics and Automation Letters, are broad AI and robotics venues rather than venues on research tools, and Nature ranks fourth mainly because four of the works the paper cites appeared there.

\begin{figure}[H]
\centering
\includegraphics[width=0.85\textwidth]{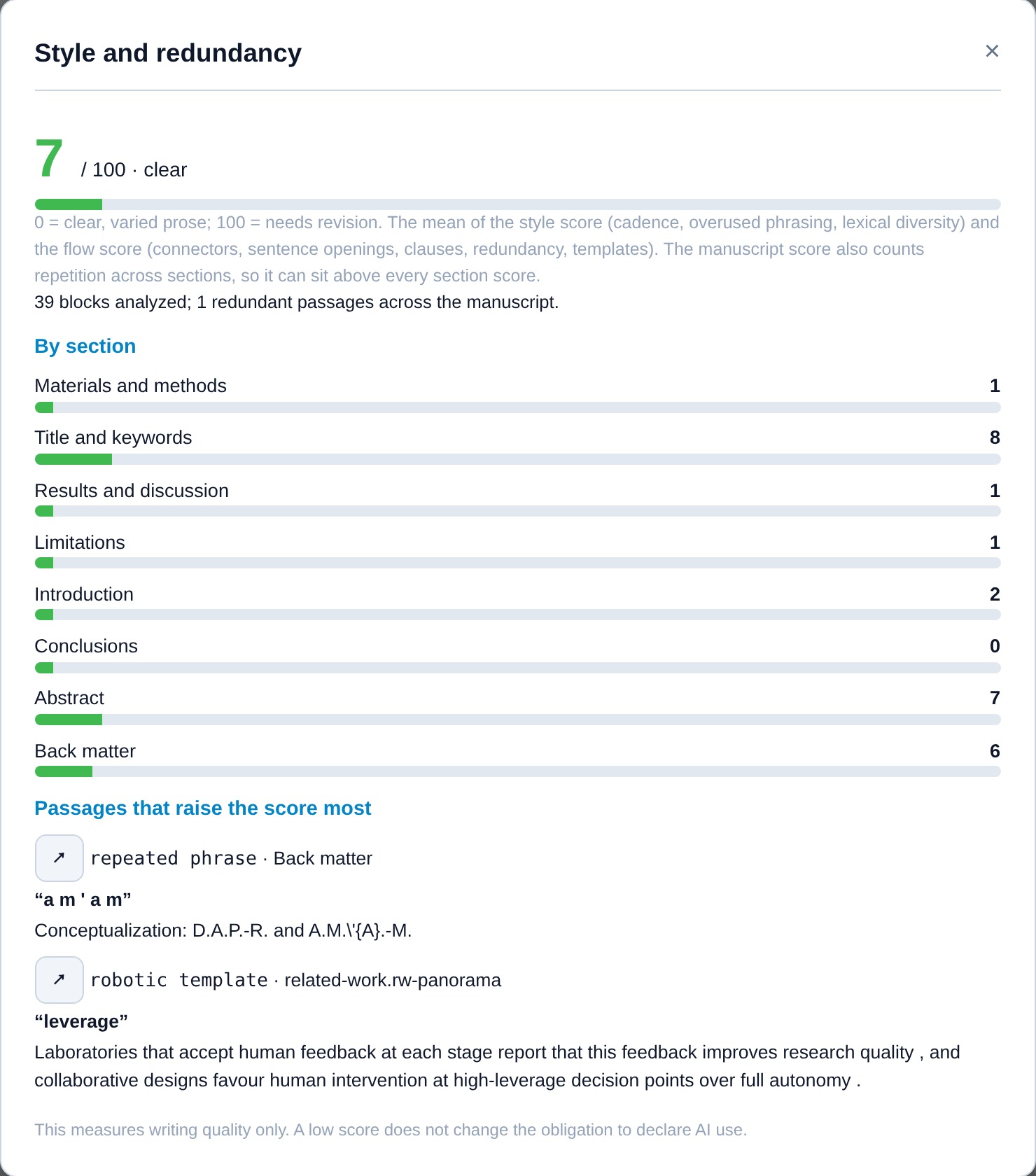}
\caption{Style and redundancy meter of this paper's manuscript: the overall score, the score of each section and the passages that raise it most.}\label{fig:ui-style}
\end{figure}

A button above the viewer opens the style and redundancy meter (Figure~\ref{fig:ui-style}). It scores the manuscript from 0, clear and varied prose, to 100, prose that needs revision, as the mean of a style score (cadence, overused phrasing, lexical diversity) and a flow score (connectors, sentence openings, clauses, redundancy, templates), and it adds repetition across sections. At capture, the manuscript scored 7 of 100 over 39 blocks, with one redundant passage, and the meter listed a score per section and the passages that raise the score most, each linked to its block. It states that it measures writing quality only and that a low score does not change the obligation to declare AI use; the style pass of this paper used the same measures.

\begin{figure}[H]
\centering
\includegraphics[width=\textwidth]{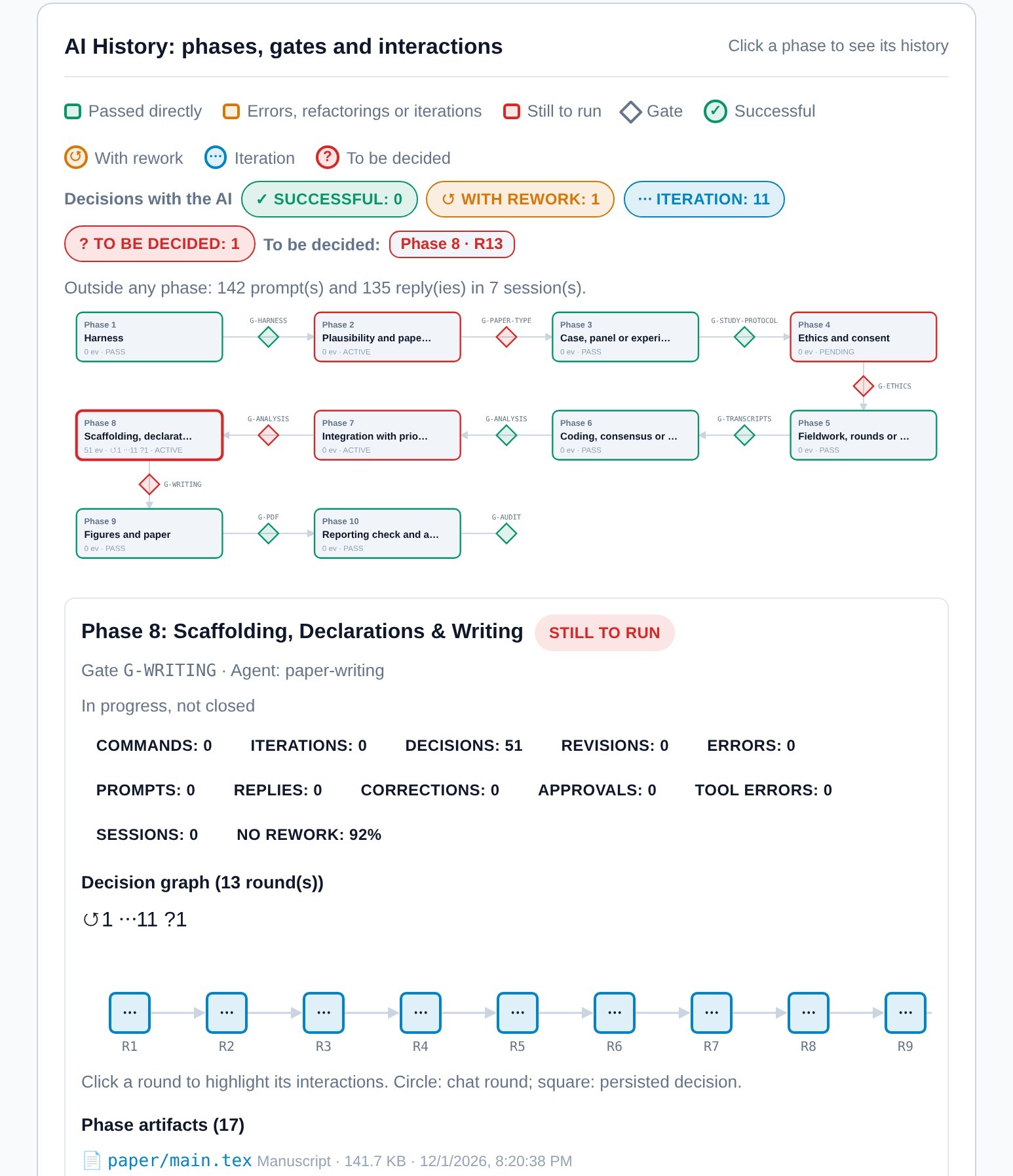}
\caption{AI History tab of this paper's workspace: decisions with the AI by outcome, chat sessions outside the phases, the phase map, and the history of the writing phase opened below it.}\label{fig:ui-history-phase}
\end{figure}

The AI History tab records how this paper was produced with the agents (Figure~\ref{fig:ui-history-phase}). Above the phase map, it counts the decisions taken with the AI by outcome (one with rework, eleven iterations and one still to be decided) and the chat sessions that sit outside any phase: 142 prompts and 135 replies in seven sessions, held in Claude Code and Antigravity. Clicking a phase opens its history. For the writing phase, it shows the gate and the agent that owns it, 51 recorded decisions over 13 rounds, 92\% of them without rework, the 17 artefacts that the phase changed, and each interaction with its round, date, actor and the artefact it touched, such as the declaration of the author roles or the operator's decision to decline experiments for this qualitative paper.

\begin{figure}[H]
\centering
\includegraphics[width=\textwidth]{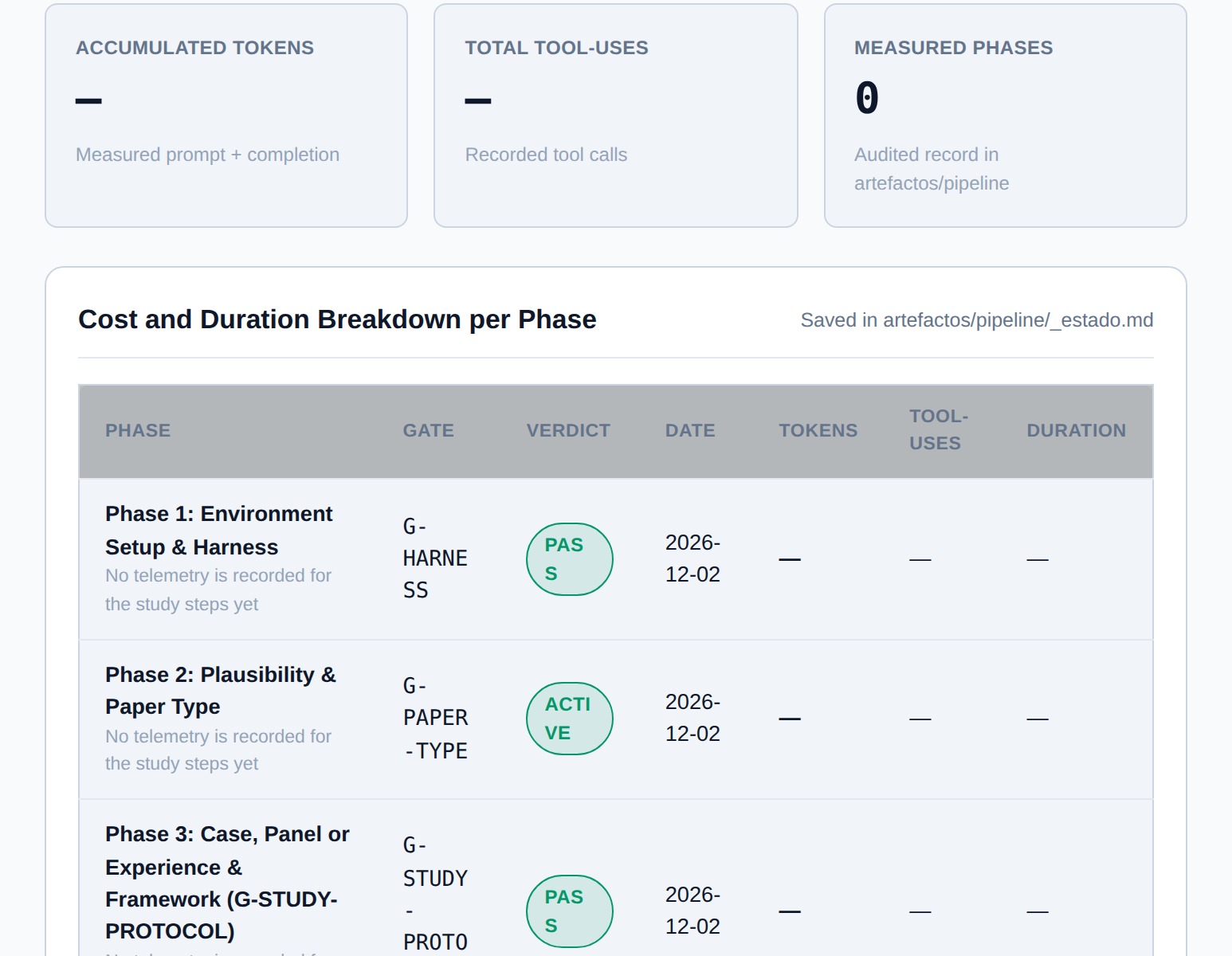}
\caption{Telemetry and Costs tab of this paper's workspace: no telemetry is recorded, so the counters and the token, tool-use and duration cells show a dash instead of a number.}\label{fig:ui-telemetry}
\end{figure}

Finally, the Telemetry and Costs tab lists each phase with its gate, verdict and date, and columns for tokens, tool uses and duration (Figure~\ref{fig:ui-telemetry}). This workspace records no telemetry for its steps, and release 0.89.2 says so: each cell shows a dash, each row carries the note that no telemetry is recorded yet, and the header counters show a dash and zero measured phases. Earlier releases filled the same cells on the applied AI line with default values written in the dashboard's code.

\subsection{What the case shows}\label{sec:case-design}

The workspace files, read at the time of writing, record five artefacts. The latest revision of the proposal is published, with its graph rendered beside it so that each claim can be traced to a placed system. The novelty gate is approved, and its record holds a rationale, the date and the actor. The experimental protocol exists in twenty-three versions, each kept so that a later version can be compared with an earlier one, and three implementation entries are registered, one of them a set of worktrees. No proof of concept with a complete discussion is recorded, so the case reports that absence instead of inferring a result from it.

Four observations about the design follow from these records and from the tabs, none of them a performance measurement. The first is that a gate blocks a stage until its decision is recorded. The Experiments tab keeps the full experiment locked until the proof of concept is verified, the Novelty tab holds the writing of the manuscript until the researcher decides, and each decision is stored with its rationale and date. In this workspace, the proof-of-concept gate was approved for an earlier version of the protocol and the novelty gate six days later, and the hypothesis verdicts of Figure~\ref{fig:ui-novelty} come from that proof of concept and its experiments.

The second observation is that the atlas places the proposal among prior systems. The proposal enters the same atlas as the cited systems, and each link is drawn between two existing nodes, so a reader can check which prior systems the proposal extends. The third follows from how the files are kept: revisions are added, not overwritten. Each proposal revision and each protocol version stays on disk, so the history of a decision can be read after it is taken.

The fourth observation qualifies the first: the order of the stages is shown, not enforced. The progress view marks later phases as passed while the proposal and the proof of concept remain open (Figure~\ref{fig:ui-pipeline}), and the history view lists the two decisions still pending (Figure~\ref{fig:ui-sections-history}b). Outside the gates and the ordered proposal steps, the stage order guides the researcher rather than stopping the agent. Because a later revision reopens only the stages it affects, later phases stay marked as passed, and the dashboard shows that state.

These observations also bound what the case can support. It supports the claim that the stages are visible and recorded. It does not support any claim about the forecasting method, the accuracy of its predictions, or the superiority of one method over another; the hypothesis verdicts that the screenshots show are the study's own records and are not assessed here. The proof of concept of the current protocol version is still open, so the case shows the gates and their records but not the execution of the experiments themselves; a case read from its runs would be needed to show it.

\section{Findings and Discussion}\label{sec:results-and-discussion}

Table~\ref{tab:own-workspace} reports the observed state of this paper's own workspace, read from its files at the time of writing. The general assessment names no metric, because this qualitative paper runs no experiment of its own: each entry is a state or a count taken from a file, and each can be checked against the file it comes from. The atlas row is consistent with the design of the verbatim-evidence substrate, as its checker finds every quote verbatim in its pool abstract, and the novelty row suggests that a gate leaves a recorded decision rather than a score.

\begin{table}[!htbp]
\caption{Artefacts of the paper's own workspace as recorded in its files. Each row names the artefact, the file it is read from, and the state that file records at the time of writing.}\label{tab:own-workspace}
\footnotesize
\begin{tabular}{p{0.15\linewidth}p{0.3\linewidth}p{0.45\linewidth}}
\hline
\textbf{Artefact} & \textbf{File} & \textbf{Observed state} \\
\hline
Literature pool & \texttt{sota-pool/candidates.json} & 54 references with verbatim abstracts, in 7 families \\
\hline
Atlas & \texttt{sota-pool/atlas.json} & 43 systems, 462 planets and 59 links; the checker finds every quote verbatim in its pool abstract \\
\hline
Proposal & latest proposal revision & published, with its graph rendered beside it \\
\hline
Novelty gate & \texttt{novelty\_gate.json} & approved by the researcher with its rationale; the gate that applies to this qualitative paper, before manuscript writing \\
\hline
Experiments & runs ledger & none: no experiment was run; a planned citation-provenance protocol exists and is out of scope, and the experimental path is shown on the anonymized workspace \\
\hline
\end{tabular}
\end{table}

\begin{figure}[!htbp]
\centering
\includegraphics[width=0.92\textwidth]{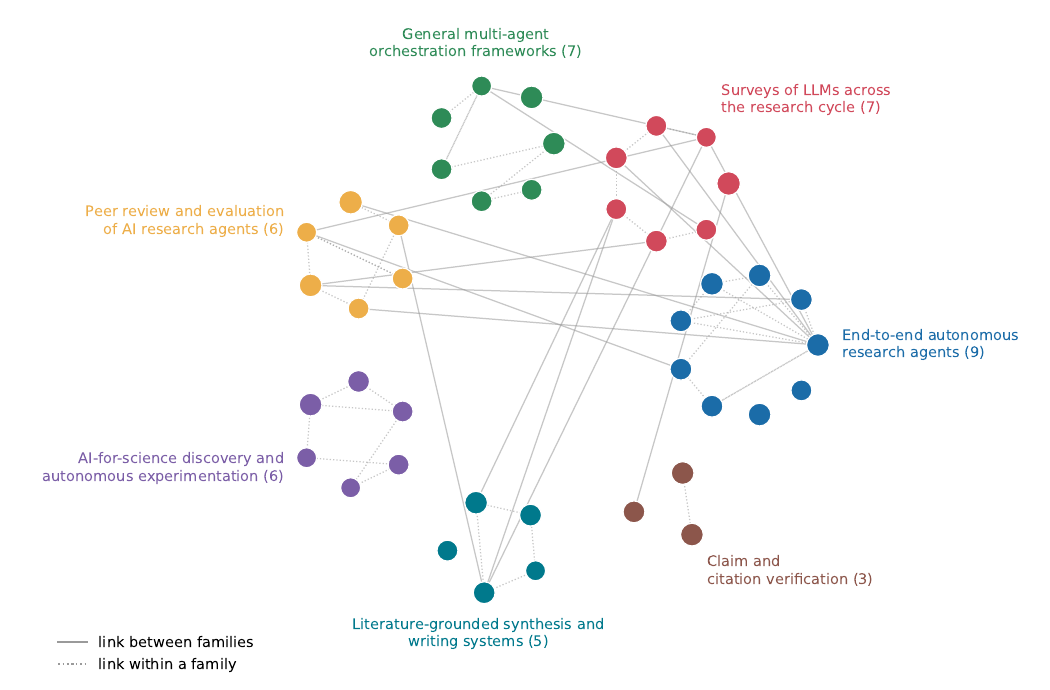}
\caption{The state-of-the-art atlas of this paper's own workspace, drawn from \texttt{sota-pool/atlas.json}. Each dot is one system, coloured by its pool family and sized by its number of planets; the number after each family name counts its systems. Solid grey lines are links between families and dotted lines are links within a family.}\label{fig:atlas}
\end{figure}

Figure~\ref{fig:atlas} draws the atlas row of the table. Each pool family forms its own cluster, and the links that cross between clusters mark the points at which the atlas relates systems of different families, which is where the proposal is placed among prior work.

The reading that follows takes each contribution of Figure~\ref{fig:proposal-overview} against the four criteria of Section~\ref{sec:introduction}.

Panel~(1) of the figure covers tutoring, criticism and approval. On the gating criterion, both workspaces record their decisions: the novelty gate of this paper is approved with its rationale (Table~\ref{tab:own-workspace}), and the anonymized workspace records an approved proof-of-concept gate followed, six days later, by an approved novelty gate, each with its rationale and date (Section~\ref{sec:framework-in-use}). Gating as such is not new (Section~\ref{sec:related-work}): explicit human decision gates already bind a research workflow to commitments made before downstream results are visible \cite{zhu2026hler}.

On the tutoring criterion, the dashboard places the mathematics tutor beside the concept map (Figure~\ref{fig:ui-concept}), and a recorded tutor turn (Figure~\ref{fig:tutor-turn}) shows what the tutor returns at each turn. In Figure~\ref{fig:comparison}, only METIS and PaperMentor state tutoring, and they tutor the writing and the methodology rather than the mathematics and the experiments. Descriptively (Figure~\ref{fig:tutor-threads}), one tutor turn comes from a human researcher. Two multi-turn threads on this paper's own workspace, with an AI agent as the disclosed learner, show the mathematics tutor raising its assessment from level 1 to level 3 as the answers changed and the experiments tutor assessing the maturity of a design. Human use is the weaker record: across the nine Papersmith workspaces of the group stored on the corresponding author's machine, human researchers produced a single tutor turn (on 30 October 2026, later copied into a second workspace), at level 0, and no experiments-tutor turn. The tutors are optional panels that no gate requires, and the likely lesson is that a tutor that nothing asks for goes unused; tying a recorded assessment to the gate it precedes is the design change this experience suggests. The case therefore shows that the tutors run, record and change their assessment as the answers change, not that tutoring improves a human researcher's understanding.

The AI History tab extends the tutoring criterion from single turns to the whole production (Figure~\ref{fig:ui-history-phase}). It keeps, per phase, each decision with its date, actor and artefact, and the chat sessions with their counts. A researcher can therefore follow two strands at once: what was learnt and decided about the paper's concepts, through the rounds of the proposal and the tutor threads, and how the AI was used, through what was delegated to an agent, what was iterated and what was decided at a gate. That record is how Papersmith tries to reconcile the pursuit of scientific novelty with a good use of AI. The novelty is decided at gates by the researcher, the agents' contributions are recorded instead of being absorbed into the text, and each decision that the record attributes to the researcher is one they took and can be asked to explain, which is how the design intends to strengthen their learning and experience. Whether researchers read their history this way is not measured here; the design keeps the human in the loop and keeps the evidence of it.

Panel~(2) anchors every citation to a verbatim quote. On the anchoring criterion, the reading is a count: all 462 atlas quotes are verbatim in their pool abstracts, and each of the 96 citations of this manuscript, counted once per block of text, carries a quote located byte for byte in the ingested full text of its source. Evidence-locked citation rules have already been reported to produce no fabricated citations in a controlled benchmark \cite{jha2026paperpilot}, so anchoring is not novel by itself. The checker decides that a quote exists in its source, not that the source supports the claim, so the support of each claim is not measured.

Panel~(3) keeps every intermediate state inspectable. On that criterion, each stage that a workspace reached leaves a file a reader can open (Table~\ref{tab:framework-stages}). Among runnable AI-scientist systems, only a minority release the seeds or execution traces needed to reproduce a run \cite{ding2026verificationgap}, and file-backed systems already expose their state and gates \cite{wang2026sibyl}, so inspectable state is not new either. End-to-end agents are presented as frameworks for fully automatic scientific discovery \cite{lu2024aiscientist}, yet on a benchmark of complete research experiments, leading agents reached a success rate of 0.5\% on complete, executable experiments \cite{kon2025expbench}. The coverage of the whole cycle by decoupled skills remains argued, not measured.

\section{Limitations}\label{sec:limitations}
The case is a qualitative description and not a measurement: no rate of claim support, gate use or understanding is computed. The multi-turn tutor threads used an AI agent as the learner, so they test the mechanism and not human learning, and the effect of tutoring on what a researcher understands is not measured.

The production cycle is a predefined decomposition into fixed stages, so a research step that the decomposition does not name has no stage of its own, and the paper cannot claim that the cycle covers it. As in assembly-line decompositions, assigning roles and stages in advance makes each step auditable but leaves no place for an unforeseen action \cite{hong2023metagpt}. The ingestion stage reads a pool of abstracts and the full texts of the cited references, whereas retrieval-augmented systems search corpora of millions of papers \cite{asai2024openscholar}, so the atlas can miss prior work that the pool did not reach. This paper's own study runs no experiment, which keeps every statement tied to artefacts a reader can open. It also means that the experimental stages and gates are illustrated on one workspace and not tested across many, a scale that benchmarks of complete research experiments reach \cite{kon2025expbench}. The gates bind the dashboard but not a terminal command, so an agent or a command can still write an artefact of a locked phase, and the claim of the first contribution is bounded to the researcher's interface. Decision architectures in which human gates bind the whole workflow exist \cite{zhu2026hler}.

Three decisions in the case study bound what its assessment can establish. First, the case reads two workspaces, so it cannot assert how the framework behaves on workspaces it never produced; benchmarks that grade agents on large externally sourced task populations \cite{starace2025paperbench} show the scale that such a claim would need. Second, the judgment of whether a claim is supported rests with the authors: a deterministic checker makes every verdict repeatable, yet it decides only that a quote exists in its source, and even the work that defined citation recall and precision leaves a deeper human analysis of citation accuracy to future work \cite{asai2024openscholar}. Third, the case is read at a single snapshot of each workspace, and evaluations of language-model output are known to vary between readings \cite{chang2024survey}, so no claim is made that the reading would reproduce over time.

The position of the authors also shapes the reading. They developed Papersmith, chose the workspaces the case reads, scored the cells of Figure~\ref{fig:comparison} from the abstracts, directed the AI learner of the tutor threads and judged the outcome. Figure~\ref{fig:comparison} was scored by a single reader and checked by the final-judge agent, which corrected two cells; no second human coder scored it independently. Every artefact the case cites can be reopened, but the interpretation of those artefacts is the authors' own.

Papersmith also carries risks beyond its technical limits. Cheaper production of papers can feed low-quality submissions and add load to review systems, a risk that the authors of one end-to-end research system name themselves as taxing overwhelmed review systems \cite{lu2026endtoend}. A verbatim anchor can be over-trusted as evidence of support. A tutor can also give a false sense of understanding when its assessment is taken as proof.

\section{Conclusions}\label{sec:conclusions}
This work introduced Papersmith, a framework that supports researchers throughout the construction of a scientific paper instead of producing the paper in their place. Its production cycle rests on three contributions. Its tutors are designed to build understanding of the concepts, the mathematics and the experiments, its judges review every artefact, and no decisive step proceeds until a human decision is recorded at its gate. The verbatim-evidence substrate ties every citation to a quote that can be found, byte for byte, in its source. Decoupled workspace orchestration runs every skill of the cycle, the experiments included, as a separate workspace. What distinguishes the framework is the tutoring: its aim is that novelty be pursued as a team and that every turn of the work be decided by a researcher who was helped to understand it, an aim that this paper describes and does not yet measure.

Three findings follow from the case. In both workspaces the gates leave a recorded decision with its rationale and date, and in the anonymized one the verification of the proof of concept precedes the novelty decision. The atlas and the citations of this manuscript are anchored verbatim, so every anchor can be checked against its source, and each stage that a workspace reached leaves a file that can be opened. Gates and file-backed state are shared with the closest prior work, and a related result from another group supports evidence locking \cite{jha2026paperpilot}. The tutors are not shared. They add what feedback on a finished draft cannot: the researcher meets the formulation and the protocol while they are being decided, and is asked to explain them.

For the researcher who writes the paper, the design means that each intermediate artefact can be audited while the manuscript is written, that a tutor is at hand wherever a concept or a procedure is decided, and that the AI History keeps the record of what was decided and of how the agents were used. In the group's workspaces, however, human researchers have so far produced a single tutor turn. Whether tying the tutor's assessment to the gate it precedes changes that use, and whether the resulting papers are ones their authors can better defend, is what the measured study proposed below must establish.

Future work follows from the stated limitations. The measured study should report the support rate of anchored claims, the effect of tutoring on what researchers understand, using the assessments that the tutors record, and the coverage of the full cycle on workspaces that the framework did not produce, against benchmarks of complete research experiments \cite{kon2025expbench}. Two extensions of the design follow as well: retrieving passages across corpora far larger than a pool of abstracts \cite{asai2024openscholar}, and testing whether roles and stages assigned in advance still cover an action that the decomposition did not foresee \cite{hong2023metagpt}.

\section*{Back matter}

\textbf{Author contributions:} Conceptualization: D.A.P.-R. and A.M.\'{A}.-M. Software: C.A.P.-A., L.M.I.-S., J.S.M.-R., C.A.C.-A., A.F.C.-U. and A.M.\'{A}.-M. Investigation: C.A.P.-A., L.M.I.-S., J.I.M.-M. and A.M.\'{A}.-M. Writing -- original draft: D.A.P.-R. and A.M.\'{A}.-M. Writing -- review \& editing: L.M.I.-S., J.I.M.-M. and A.M.\'{A}.-M. Supervision: G.C.-D., J.I.M.-M. and A.M.\'{A}.-M. All authors have read and agreed to the published version of the manuscript.

\textbf{Funding:} This research received no external funding.

\textbf{Data availability:} This expository study generated no datasets; the workspace artefacts its case study reads are available from the authors on request, and the anonymized workspace it illustrates is not public.

\textbf{Code availability:} The code of the papersmith framework, which this study presents, is openly available at \url{https://github.com/LIAUNAL/papersmith-ai} (accessed on 2026-11-10).

\textbf{Conflicts of Interest:} The authors developed Papersmith, the framework this paper describes and assesses. They declare no other conflicts of interest.

\textbf{Declaration on the use of AI:} During the preparation of this work, the authors used AI agents orchestrated by the Papersmith framework (\url{https://github.com/LIAUNAL/papersmith-ai}) in its current release, version 0.89.2 of 2 December 2026, which is the release installed in this paper's workspace and the one whose catalogue Section~\ref{sec:paper-types} describes. The agents ran through Claude Code, antigravity and pi, and were used to deliberate the research proposal, to record the researcher declarations, to draft and revise the manuscript text, to capture the dashboard screenshots, and to act as the disclosed learner of the tutor threads of Section~\ref{sec:framework-in-use}. The authors reviewed and edited all generated content and take full responsibility for the content of this publication.

\begingroup\footnotesize\singlespacing
\bibliographystyle{unsrtnat-keepcase}
\bibliography{refs}
\endgroup
\end{document}